\pdfoutput=1
\documentclass[11pt,letterpaper]{article}
\usepackage[margin=1in]{geometry}
\usepackage[T1]{fontenc}
\usepackage[utf8]{inputenc}
\usepackage{lmodern}
\usepackage{amsmath,amssymb,amsthm,bm}
\usepackage{microtype}
\usepackage{algorithm,algorithmic}
\usepackage[round,authoryear]{natbib}
\usepackage[font=small,labelfont=bf]{caption}
\usepackage[hidelinks]{hyperref}
\usepackage{xurl}
\newcommand{\RETURN}{\STATE\textbf{return}\ }
\numberwithin{equation}{section}
\usepackage{mathtools}
\usepackage{graphicx,booktabs,array,multirow}
\usepackage{placeins,needspace}
\usepackage{xcolor}
\definecolor{paperblue}{HTML}{416DAA}
\definecolor{papergreen}{HTML}{278567}
\definecolor{paperred}{HTML}{C44E52}
\definecolor{papergray}{HTML}{505967}
\usepackage{tikz}
\usetikzlibrary{arrows.meta,positioning}
\usepackage[most]{tcolorbox}

\theoremstyle{plain}
\newtheorem{theorem}{Theorem}[section]
\newtheorem{lemma}{Lemma}[section]

\newtheorem{corollary}{Corollary}

\theoremstyle{definition}
\newtheorem{definition}{Definition}[section]
\newtheorem{assumption}{Assumption}[section]
\newtheorem{remark}{Remark}[section]

\DeclareMathOperator{\tr}{tr}
\DeclareMathOperator{\Cov}{Cov}
\newcommand{\E}{\mathbb{E}}
\newcommand{\R}{\mathbb{R}}

\newcommand{\norm}[1]{\lVert #1\rVert}

\newcommand{\D}{\mathcal D}

\newtcolorbox{researchquestions}{
	enhanced,
	colback=black!3,
	colframe=black!65,
	boxrule=0pt,
	leftrule=1.2pt,
	sharp corners,
	left=9pt,
	right=9pt,
	top=7pt,
	bottom=7pt,
	before skip=9pt,
	after skip=9pt,
	fontupper=\normalsize
}

\title{Preconditioning and Momentum Are All You Need\\
for High-Dimensional Linear Regression}
\author{%
  Haiyuan Wan$^1$ \qquad Cong Fang$^{2,}$\thanks{Corresponding author.}\\[0.6em]
  {\normalsize $^1$School of Physics, Peking University}\\
  {\normalsize $^2$School of Intelligence Science and Technology, Peking University}\\[0.4em]
  {\small\texttt{wanhaiyuan@stu.pku.edu.cn}\quad\texttt{fangcong@pku.edu.cn}}%
}
\date{}
\hypersetup{
  pdftitle={Preconditioning and Momentum Are All You Need for High-Dimensional Linear Regression},
  pdfauthor={Haiyuan Wan and Cong Fang},
  pdfkeywords={Linear regression, stochastic optimization, momentum, preconditioning}
}

\begin{document}
\raggedbottom
\maketitle

\begin{abstract}
High-dimensional linear regression is a canonical model for studying streaming gradient-based algorithms and has attracted wide attention in recent years. Under the assumption that both the covariates and the target function admit standard power-law decays in the spectrum, it is known that Stochastic Gradient Descent (SGD) can achieve generalization under a wide range of settings even without an explicit regularizer. However, it remains largely open whether such gradient-based algorithms can achieve optimal generalization under all regimes. In this paper, we consider memory-constrained gradient-based algorithms. For an algorithm that requires storing $\mathcal O(m+1)$ vectors, we show that preconditioned momentum SGD achieves a convergence rate of $\widetilde{\mathcal O}\bigl(N^{-(b-1)/b}+N^{-\frac{(2a-1)(b-1)}{a^2}}{(m+1)}^{-\frac{(a-1)^2(b-1)}{a^2}}\bigr)$, and when $m+1\gtrsim N^{\left[\frac{a^2/b-(2a-1)}{(a-1)^2}\right]_+}$, attains statistically optimal rates up to logarithmic factors, with $a>1$ and $b>1$ being the decay rates of the covariates and the target function, respectively. Our results provide a strong theoretical justification for the preconditioning technique commonly used in machine learning.
\end{abstract}

\section{Introduction}\label{sec:intro}
	High-dimensional linear regression is a canonical model that serves as a cornerstone of modern learning theory. On the one hand, it subsumes classical non-parametric regression in reproducing kernel Hilbert spaces, where the spectral decay of the covariate covariance operator and the smoothness of the target function jointly govern the achievable estimation rates \citep{caponnetto2007,dieuleveut2016}. On the other hand, it may be viewed as a tractable simplification of neural network training, since neural tangent kernel theory shows that, in the overparameterized regime, wide networks evolve as linear models over fixed feature representations \citep{jacot2018}. Crucially, this simplification retains the heterogeneity that pervades practical learning, including signal magnitude with respect to the response and the structure of the gradient noise, but allows a more precise analysis of the learning dynamics. As a result, it has thus become a platform for understanding the implicit regularization of stochastic gradient algorithms and a broad spectrum of generalization phenomena, including neural scaling laws \citep{atanasov2024,lin2025datareuse}, emergence \citep{reeves2019sparse,reeves2019singleletter}, and weak-to-strong generalization \citep{burns2023,wu2026knowledge}.
	
	In high-dimensional linear regression, a common and analytically tractable simplification is to posit polynomial decay rates for the problem's spectral quantities: one assumes that the Hessian eigenvalues decay as $\lambda_i \asymp i^{-a}$ and that the optimum satisfies a source condition $\lambda_i (w_*^{(i)})^2 \lesssim i^{-b}$, with exponents $a>1$ and $b>1$ governing the hardness of learning. These assumptions mirror precisely the standard capacity and smoothness conditions in kernel regression, where $a$ controls the effective dimension of the RKHS and $b$ the smoothness of the target function, and they directly yield explicit scaling laws through the bias--variance decomposition for gradient-based algorithms \citep{caponnetto2007,dieuleveut2016,zou2021,wu2022}. Recent results provide an intriguing demonstration that in this setting single-pass SGD can achieve generalization even when the sample size $N$ is smaller than the dimension $d$ without any explicit regularizer, reflecting the strong implicit regularization of SGD over learning \citep{zou2021,wu2022}. It is known that SGD with an exponentially decaying step size schedule achieves dimension-free, instance-dependent rates $\widetilde{\mathcal{O}}\!\left(N^{-(b-1)/b}\right)$ \citep{wu2022}. With momentum acceleration, the analysis of \citet{zhang2024} yields an accelerated bias term of convergence order $\widetilde{\mathcal{O}}\!\left(N^{-2(b-1)/a}\right)$, despite a rather strong assumption.\footnote{They assumed a global, iterate-independent bound on the gradient-noise covariance, rather than the standard fourth-moment condition on the covariates and covariance bound on the label noise.} While the optimal rate, i.e., the information-theoretic lower bound, is $\Omega\!\left(N^{-(b-1)/b}\right)$, this indicates that when $a\le2b$, their momentum method is statistically optimal under the stated noise assumption and generalizes well for problems with slowly decaying covariate spectra, whereas for rapidly decaying spectra it remains insufficient. Thus it remains open how single-pass gradient algorithms can attain the optimal rate for all $a>1$ and $b>1$.

	We consider memory-constrained single-pass SGD algorithms, in which the learner may store only a limited number of vectors and is thus unable to access the full covariance structure of the problem. We propose a preconditioned momentum SGD algorithm in which the preconditioner uses $\mathcal{O}(m)$ vectors to store an approximation to the top eigenspace of the Hessian together with its corresponding eigenvalues, and prove the rate $\widetilde{\mathcal O}\bigl(N^{-(b-1)/b}+N^{-\frac{(2a-1)(b-1)}{a^2}}(m+1)^{-\frac{(a-1)^2(b-1)}{a^2}}\bigr)$. Consequently, $m+1\gtrsim N^{\rho(a,b)}$, where $\rho(a,b)=[(a^2/b-(2a-1))/(a-1)^2]_+$, suffices to attain the statistical rate up to logarithmic factors. We further establish a matching rank-dependent lower bound for an algorithm class that allows low-rank preconditioning and includes a wide range of momentum schemes, suggesting that the required memory is near optimal in specific scenarios. The key algorithmic insight is as follows: the top eigenspace carries a large fraction of the signal and can therefore be extracted efficiently, and using it as a preconditioner allows the remaining, bulk part of the spectrum to be treated with a substantially larger effective step size, which accelerates convergence along the directions that would otherwise be limited by the small eigenvalues. However, the analysis still requires additional technical treatment where we carefully control the error introduced by approximating the top eigenspace and establish that the function value remains bounded below throughout the learning process.
	
	Preconditioning is a technique commonly used in machine learning, both in classical models such as kernel regression in the offline setting and in modern large-scale models such as Transformers, where sophisticated optimizers like Shampoo \citep{gupta2018} and SOAP \citep{vyas2024} can be viewed as instances of preconditioning methods. The implications of our results are twofold: (i) for faster decaying problems, preconditioning is efficient in achieving better generalization performance, thereby providing a strong theoretical justification for the preconditioning technique; and (ii) in order to maintain good generalization performance over a longer time, one requires more memory space to store eigenspaces. As a result, our results suggest that memory may become the bottleneck for faster generalization in high-accuracy or long-time training in the streaming setting. The contributions of our paper are summarized as follows:
	\begin{itemize}
    \item \textbf{A memory-constrained preconditioned momentum algorithm.} We propose a single-pass SGD algorithm that pairs momentum with a preconditioner storing an approximation to the top eigenspace and its eigenvalues within an $\mathcal O(m+1)$-vector budget.
    \item \textbf{Optimality and a memory-dependent lower bound.} We establish the rate
    \[
    \widetilde{\mathcal O}\Bigl(N^{-(b-1)/b}
    +N^{-\frac{(2a-1)(b-1)}{a^2}}(m+1)^{-\frac{(a-1)^2(b-1)}{a^2}}\Bigr)
    \]
    for the proposed algorithm and show that it attains the statistically optimal rate when $m\gtrsim N^{\rho(a,b)}$ for all $a>1$ and $b>1$. We also demonstrate that its required memory is near optimal in specific scenarios.
\end{itemize}

	\section{Related Work}
\noindent\textbf{SGD and momentum in linear regression.} The implicit regularization of SGD enables generalization without an explicit regularizer, with its statistical performance governed by covariance decay, target smoothness, and the training horizon \citep{dieuleveut2016,zou2021,wu2022}. Improving this statistical efficiency through momentum requires controlling noise amplification: although acceleration is optimal in deterministic smooth convex optimization \citep{nesterov1983}, standard momentum schemes need not accelerate stochastic optimization \citep{kidambi2018}. For quadratic objectives, \citet{dieuleveut2017} established accelerated bias decay with optimal-order variance under additive noise, while \citet{jain2018} showed that acceleration can also tolerate the multiplicative noise of least-squares stochastic gradients. In overparameterized regression, \citet{li2024asgd} quantified how momentum trades faster bias decay in low-curvature directions against increased variance. Under a global gradient-noise bound, \citet{zhang2024} further characterized the specific spectral and source regimes where momentum attains statistical optimality. Our work shows how preconditioning improves this trade-off, enabling streaming momentum SGD to attain optimal sample complexity across all spectral and source regimes, under standard noise assumptions.

\noindent\textbf{Analysis of preconditioning methods.} Preconditioning has a well-established theoretical foundation in convex optimization: Newton's method achieves local quadratic convergence under standard regularity conditions, L-BFGS admits linear convergence on uniformly convex objectives, and Newton Sketch obtains condition-number-independent guarantees for self-concordant objectives \citep{boyd2004,liu1989,pilanci2017}. The same geometric principle is fundamental to statistical estimation, where Fisher scoring and natural-gradient learning scale updates by inverse Fisher information \citep{nelder1972,amari1998}. In the offline RKHS setting, FALKON combines preconditioning with iterative solvers to attain statistically optimal rates \citep{rudi2017falkon}, while EigenPro uses spectral rescaling to accelerate gradient-based learning \citep{ma2017eigenpro}. For least squares, \citet{su2024preconditioning} showed that preconditioning improves SGD's implicit regularization and established risk comparisons with ridge regression. Our work shows that a streaming algorithm combining preconditioning and momentum suffices to attain statistical optimality.

    \section{Problem Setup and Preliminaries}
	We use bold lowercase letters for vectors and bold uppercase letters for matrices; scalar coordinates and parameters are italic.
	For $z\in\mathbb R$, let $[z]_+:=\max\{z,0\}$.
	The identity matrix is denoted by $\mathbf I$, with its dimension determined by context.
	For vectors, $\norm{\cdot}=\norm{\cdot}_2$ is the Euclidean norm; for matrices, $\norm{\cdot}_{\mathrm{op}}$ and $\norm{\cdot}_{\mathrm F}$ are the operator and Frobenius norms, respectively.
For a positive semidefinite matrix $\mathbf C$, we write $\norm{\mathbf w}_{\mathbf C}^2:=\mathbf w^\top\mathbf C\mathbf w$; $\mathbf C\preceq\mathbf D$ means that $\mathbf D-\mathbf C$ is positive~semidefinite.
Relative to the eigenbasis $(\mathbf v_i)_{i=1}^d$ defined in \eqref{eq:eigenbasis} below, we denote the coordinates of $\mathbf w$ by $w^{(i)}:=\mathbf v_i^\top\mathbf w$.

	\subsection{Assumptions}
	\label{sec:assumptions}
	We consider linear regression with i.i.d. observations
	$(\mathbf{x}_t,y_t)\sim\D$, $t=0,\ldots,N-1$, where $\mathbf{x}_t\in\R^d$ and $y_t\in\R$.
	The population objective is
	\begin{equation}\label{eq:population}
		\min_{\mathbf{w}\in\R^d} f(\mathbf{w}),\qquad
		f(\mathbf{w}):=\frac12\E_{(\mathbf{x},y)\sim\D}(y-\mathbf{x}^\top \mathbf{w})^2.
	\end{equation}
	The samples follow the model $y=\mathbf{x}^\top \mathbf{w}_*+\varepsilon$, with noise specified below.
	Write $\mathbf{H}:=\E[\mathbf{x}\mathbf{x}^\top]\succ0$ for the second-moment matrix, which is also the Hessian of $f$.
	Its eigendecomposition is
	\begin{equation}\label{eq:eigenbasis}
		\mathbf{H}=\sum_{i=1}^d\lambda_i \mathbf{v}_i \mathbf{v}_i^\top,
		\qquad \lambda_1\ge\cdots\ge\lambda_d>0,
	\end{equation}
	where $(\mathbf{v}_i)_{i=1}^d$ is a fixed orthonormal eigenbasis.

	\begin{assumption}[Fourth-moment control]\label{ass:covariates}
		The covariates are centered, and there exists a constant $K_4\ge3$ such that, for every positive semidefinite matrix $\mathbf A\in\R^{d\times d}$,
		\begin{equation}\label{eq:bounded-kurtosis}
			\E\!\left[\mathbf x\mathbf x^\top\mathbf A\mathbf x\mathbf x^\top\right]
			\preceq K_4\tr(\mathbf H\mathbf A)\mathbf H.
		\end{equation}
	\end{assumption}
	
	\begin{assumption}[Label noise]\label{ass:noise}
		The residual $\varepsilon=y-\mathbf{x}^\top \mathbf{w}_*$ satisfies
		\begin{equation}\label{eq:label-noise}
			\begin{gathered}
				\E[\varepsilon\mid \mathbf{x}]=0,\qquad\E\varepsilon^2<\infty,\\
				\bm{\Sigma}_\varepsilon:=\E[\varepsilon^2\mathbf{x}\mathbf{x}^\top]\preceq\sigma^2\mathbf{H}
			\end{gathered}
		\end{equation}
		for a constant $\sigma>0$.
	\end{assumption}
	
	\begin{remark}[Structured gradient noise]\label{rem:noise}
		Assumptions~\ref{ass:covariates} and~\ref{ass:noise} control the covariate and label contributions to stochastic gradient noise.
		The same matrix fourth-moment upper bound and noise-covariance bound $\bm\Sigma_\varepsilon\preceq\sigma^2\mathbf H$ are widely adopted in previous analyses of SGD \citep{zou2021,wu2022} and ASGD \citep[Assumptions 3.2--3.3]{li2024asgd}.
		The same noise-covariance bound also appears in \citet{bach2013,jain2018}.
	\end{remark}
	
	\begin{assumption}[Spectral decay and source condition]\label{ass:spectrum}
		There exist constants $a,b>1$, $0<c_-\le c_+$, and $A>0$ such that, in the eigenbasis \eqref{eq:eigenbasis},
		\begin{equation}\label{eq:spectral-source}
			\begin{gathered}
				c_-i^{-a}\le\lambda_i\le c_+i^{-a},\quad\lambda_i(w_*^{(i)})^2\le Ai^{-b},\\1\le i\le d.
			\end{gathered}
		\end{equation}
	\end{assumption}
	
	\begin{remark}[Spectral complexity and target smoothness]\label{rem:decay}
		Polynomial eigenvalue decay and source conditions are commonly used in nonparametric regression and high-dimensional optimization to describe the complexity of the covariates and the smoothness of the target \citep{caponnetto2007,dieuleveut2016,zhang2024}.
		In the RKHS formulation, $\lambda_i$ are the eigenvalues of the covariance operator, and $\sqrt{\lambda_i}w_*^{(i)}$ are the target's coefficients in the corresponding $L^2$ eigenbasis.
		The source condition therefore implies that the target belongs to the interpolation space $[\mathcal H]^s$ of the RKHS $\mathcal H$ for $0\le s<(b-1)/a$.
		In particular, $b>a+1$ suffices for membership in $\mathcal H$, while the assumption also accommodates rougher targets.
		The source condition controls the prediction norm $\norm{\mathbf{w}_*}_{\mathbf{H}}$ uniformly in $d$, without requiring a dimension-uniform bound on the Euclidean norm $\norm{\mathbf{w}_*}_2$ or a dimension-uniform positive lower bound on $\lambda_d(\mathbf{H})$.
		As discussed in the introduction, the exponents $a$ and $b$ govern the spectral bias--variance trade-off, yielding explicit generalization rates and allowing us to characterize when momentum and preconditioning attain statistical optimality.
	\end{remark}
	
	Under these assumptions, $\mathbf{w}_*$ is the unique minimizer of \eqref{eq:population}, and the excess risk is
	\begin{equation}\label{eq:excess-risk}
		\mathcal E(\mathbf{w}):=f(\mathbf{w})-f(\mathbf{w}_*)=\frac12\norm{\mathbf{w}-\mathbf{w}_*}_{\mathbf{H}}^2.
	\end{equation}
		For gradient-based methods, the population Hessian $\mathbf{H}$ is unavailable.
	We access each observation through its sample loss and gradient,
	\[
	\begin{aligned}
		\widehat f_t(\mathbf{w})&:=\tfrac12(y_t-\mathbf{x}_t^\top \mathbf{w})^2,\\
		\widehat{\nabla} f_t(\mathbf{w})&:=\nabla\widehat f_t(\mathbf{w})=\mathbf{x}_t(\mathbf{x}_t^\top \mathbf{w}-y_t).
	\end{aligned}
	\]

	Let $\mathcal F_t$ be the $\sigma$-field generated by the preceding observations and algorithmic randomness. For an $\mathcal F_t$-measurable query $\mathbf u_t$, Assumption~\ref{ass:noise} gives
	\[
	\E[\widehat{\nabla} f(\mathbf{u}_t)\mid\mathcal F_t]
	=\nabla f(\mathbf{u}_t)=\mathbf{H}(\mathbf{u}_t-\mathbf{w}_*).
	\]
	
	Our goal is to bound $\E\mathcal E(\widehat{\mathbf{w}}_N)$ for an estimator produced from a single pass over the $N$ samples.
	
	\subsection{Preliminaries}
	\label{sec:preliminary}
	We first establish a statistical lower bound that no algorithm can overcome and the rates attainable by SGD with and without momentum, before introducing preconditioning.
	Let $\mathcal P_d$ denote the class of regression distributions satisfying Assumptions~\ref{ass:covariates}--\ref{ass:spectrum}, with $a,b,A,\sigma,c_-,c_+,K_4$ fixed independently of $N$ and $d$.
	We use $\lesssim$, $\gtrsim$, and $\asymp$ to compare rates.\footnote{Throughout, $\lesssim$, $\gtrsim$, and $\asymp$ denote upper, lower, and two-sided bounds up to positive constants depending only on the class parameters, unless stated otherwise.}
	
	\Needspace{3\baselineskip}
	\Needspace{4\baselineskip}
	\begin{samepage}
\begin{theorem}[Statistical lower bound]\label{thm:statistical-lower}
		For every $N,d\ge1$,
		\begin{equation}\label{eq:prelim-lower}
			\inf_{\widehat{\mathbf{w}}_N}\sup_{\D\in\mathcal P_d}
			\E_\D\mathcal E(\widehat{\mathbf{w}}_N)
			\ge \frac{3}{256}\sum_{i=1}^d
			\min\!\left\{Ai^{-b},\frac{\sigma^2}{N}\right\},
		\end{equation}
		where the infimum ranges over all estimators based on $N$ independent samples.
		In particular, for sufficiently large $N$ and $d\ge D_*N^{1/b}$, with $C_{\rm low},D_*>0$ depending only on the class parameters,
		\begin{equation}\label{eq:prelim-statistical-rate}
			\inf_{\widehat{\mathbf{w}}_N}\sup_{\D\in\mathcal P_d}
			\E_\D\mathcal E(\widehat{\mathbf{w}}_N)
			\ge C_{\rm low} A^{1/b}\left(\frac{\sigma^2}{N}\right)^{(b-1)/b}.
		\end{equation}
	\end{theorem}
\end{samepage}
	The coordinatewise noise term $\sigma^2/N$ in \eqref{eq:prelim-lower} corresponds to the classical statistical rate $d\sigma^2/N$ \citep{jain2018}.
	In the overparameterized regime, \eqref{eq:prelim-statistical-rate} gives a power-law lower bound in $N$ whose exponent depends only on the source exponent $b$.
	The same statistical benchmark thus applies across different covariate spectra.
	Whereas for gradient-based methods, learning the relevant spectral directions also depends on their curvature, making the spectral exponent $a$ central to whether this benchmark can be attained.
	
	For the upper bounds, we use the two-state recursion in Algorithm~\ref{alg:asgd}.
	The parameters $0\le c<1$ and $0<\delta\le q$ remain constant during training.
	Setting $c=0$ and $q=\delta=\alpha$ recovers ordinary SGD.
	We refer to the momentum variant as ASGD; the acronym denotes acceleration, while both methods use tail averaging.
	
	\begin{algorithm}[htbp]
		\caption{(A)SGD with tail averaging}\label{alg:asgd}
		\begin{algorithmic}[1]
			\REQUIRE Sample budget $N\ge2$; parameters $0\le c<1$ and $0<\delta\le q$.
			\STATE Set $n=\lfloor N/2\rfloor$, $\mathbf{u}_0=\mathbf{w}_0=\mathbf{0}$, and $\mathbf{s}=\mathbf{0}$.
			\FOR{$t=0,\ldots,2n-1$}
			\IF{$t\ge n$}
			\STATE $\mathbf{s}\gets \mathbf{s}+\mathbf{w}_t$.
			\ENDIF
			\STATE $\mathbf{w}_{t+1}\gets\mathbf{u}_t-\delta\widehat{\nabla} f(\mathbf{u}_t)$.
			\STATE $\mathbf{u}_{t+1}\gets\mathbf{u}_t+c(\mathbf{u}_t-\mathbf{w}_t)-q\widehat{\nabla} f(\mathbf{u}_t)$.
			\ENDFOR
			\RETURN $\bar{\mathbf{w}}_n=\mathbf{s}/n=n^{-1}\sum_{t=n}^{2n-1}\mathbf{w}_t$.
		\end{algorithmic}
	\end{algorithm}
	
	\begin{theorem}[Optimality of SGD and  ASGD]\label{thm:prelim-upper}
		Under Assumptions~\ref{ass:covariates}--\ref{ass:spectrum}, there exist constants $C,N_*>0$, depending only on the class parameters, such that for $N\ge N_*$, parameters depending only on $N$ and the class parameters can be chosen so that

		\begin{align}
			\sup_{\D\in\mathcal P_d}\E_\D\mathcal E(\bar{\mathbf{w}}_n^{\mathrm{SGD}})
			&\le C N^{-\min\{(b-1)/b,\,(b-1)/a\}},\label{eq:prelim-sgd}\\
			\sup_{\D\in\mathcal P_d}\E_\D\mathcal E(\bar{\mathbf{w}}_n^{\mathrm{ASGD}})
			&\le C N^{-\min\{(b-1)/b,\,(2a-1)(b-1)/a^2\}}.\label{eq:prelim-asgd}
		\end{align}
		The bounds hold uniformly in $d$ and require $\mathcal{O}(d)$ storage, without access to $\mathbf{H}$.
		For $b\ge a$, the ASGD construction may set the momentum to zero.
		Explicit parameter choices are given in Appendix~\ref{app:prelim-proofs}.
	\end{theorem}
	
	In the regime $d\ge D_*N^{1/b}$, comparison with Theorem~\ref{thm:statistical-lower} shows that SGD is statistically \emph{optimal} when $b\ge a$, while momentum SGD is statistically \emph{optimal} over the larger region $b\ge a^2/(2a-1)$.
	For $1<b<a^2/(2a-1)$, the upper bound remains above the statistical benchmark, motivating the preconditioner studied next.

	\section{Main Results}
	\label{sec:main-results}
	\subsection{Upper Bound for Preconditioned Momentum SGD}\label{sec:main-upper}
	To close the gap left by the unpreconditioned bounds, we estimate the leading spectral directions and use them to reshape the covariance before applying momentum. This increases the effective step size in the spectral tail, allowing the method to learn statistically relevant directions under rapidly decaying spectra.

The construction divides the $N$ observations into $M$ samples for estimating a preconditioner from their covariates and $2n=N-M$ samples for training with that fixed preconditioner. Both stages are included in the sample budget and implemented in a single pass. For a correction-rank budget $m$, the preconditioned branch uses a sketch parameter $r$ with $2r\le m$. Algorithm~\ref{alg:preconditioner} constructs the preconditioner using batched Frequent Directions \citep{ghashami2016} and a shrinkage correction inspired by robust Frequent Directions \citep{luo2019rfd}, with $\mathcal O(md)$ working space. The preconditioner is returned as a scaled identity plus a low-rank correction. It has the following properties (proved in Appendix~\ref{app:pilot}).

    \begin{algorithm}[htbp]
		\caption{Constructing the preconditioner}\label{alg:preconditioner}
		\begin{algorithmic}[1]
			\REQUIRE Covariates $(\mathbf x_t)_{t=0}^{M-1}$; sketch parameter $1\le r\le d/2$; regularization $\lambda>0$.
			\STATE Set $\mathbf Q=\mathbf 0_{4r\times d}$, $j=0$, $\Delta=0$.
			\FOR{$t=0,\ldots,M-1$}
			\STATE $j\gets j+1$; $\mathbf Q_{j,:}\gets\mathbf x_t^\top$.
			\IF{$j=4r$ or $t=M-1$}
			\STATE Compute the thin SVD $\mathbf Q=\mathbf U\operatorname{diag}(s_i)\mathbf V^\top$, with $s_1\ge\cdots\ge s_{\min\{4r,d\}}\ge0$.
			\STATE $\tau\gets s_{2r}^2$; $\Delta\gets\Delta+\tau$.
			\STATE $j\gets\#\{i:s_i^2>\tau\}$.
			\STATE $\mathbf Q_{i,:}\gets\sqrt{s_i^2-\tau}\,\mathbf v_i^\top$ for $1\le i\le j$, where $\mathbf v_i=\mathbf V_{:,i}$.
			\STATE $\mathbf Q_{j+1:4r,:}\gets\mathbf 0$.
			\ENDIF
			\ENDFOR
			\STATE $\widehat\lambda\gets\lambda+\Delta/M$; $\widetilde{\mathbf H}\gets\mathbf Q^\top\mathbf Q/M$.
			\RETURN $\mathbf P=r^{-1}(\widetilde{\mathbf H}+\widehat\lambda\mathbf I)^{-1}$.
		\end{algorithmic}
	\end{algorithm}

\begin{figure}[H]
\captionsetup{skip=4pt}
		\centering
		\resizebox{.60\linewidth}{!}{%
\begin{tikzpicture}[x=1.30cm,y=2.40cm,>=Stealth,font=\fontsize{10}{11}\selectfont]
			\fill[paperblue!12] (0,0) -- (0,1) -- (1,1)
			-- plot[domain=1:2.7,samples=70] (\x,{pow(\x,-1.7)})
			-- (2.7,0) -- cycle;
			\fill[paperred!12] (2.7,0)
			-- plot[domain=2.7:6,samples=70] (\x,{pow(\x,-1.7)})
			-- (6,0) -- cycle;
			\draw[->,papergray,line width=.6pt] (0,0) -- (6.35,0) node[right,black] {$i$};
			\draw[->,papergray,line width=.6pt] (0,0) -- (0,1.23) node[above,black] {$\mu_i$};
			\draw[line width=1.2pt,paperred] (0,1) -- (1,1)
			-- plot[domain=1:6,samples=150] (\x,{pow(\x,-1.7)});
			\draw[dashed,papergray,line width=.6pt] (1,0) -- (1,1);
			\draw[dashed,papergray,line width=.6pt] (2.7,0) -- (2.7,.59);
			\draw[dashed,paperred] (4.8,0) -- (4.8,{pow(4.8,-1.7)});
			\fill[paperred] (4.8,{pow(4.8,-1.7)}) circle (1.5pt);
			\node[left] at (0,1) {$r^{-1}$};
			\node[below] at (1,0) {$r$};
			\node[below,align=center] at (2.7,0) {$\ell$\\\scriptsize Auxiliary\\\scriptsize cutoff};
			\node[below,align=center,text=paperred] at (4.8,0) {$k$\\\scriptsize Effective spectral\\\scriptsize cutoff};
			\node[align=center] at (.85,.36) {Spectral\\head};
			\node at (4.5,.35) {Spectral tail};
			\node[above] at (3.4,.67) {$r^{a-1}i^{-a}$};
			\draw[->,papergray,line width=.6pt] (3.4,.65) -- (3.4,{pow(3.4,-1.7)+.03});
		\end{tikzpicture}%
}
		\caption{Spectral shaping by the rank-$2r$ preconditioner. The curve depicts the envelope $r^{-1}\min\{1,(r/i)^a\}$. The auxiliary cutoff $\ell$ separates noise contributions, while $k$ marks the effective learning cutoff.}
        \label{fig:preconditioned-spectrum}
	\end{figure}
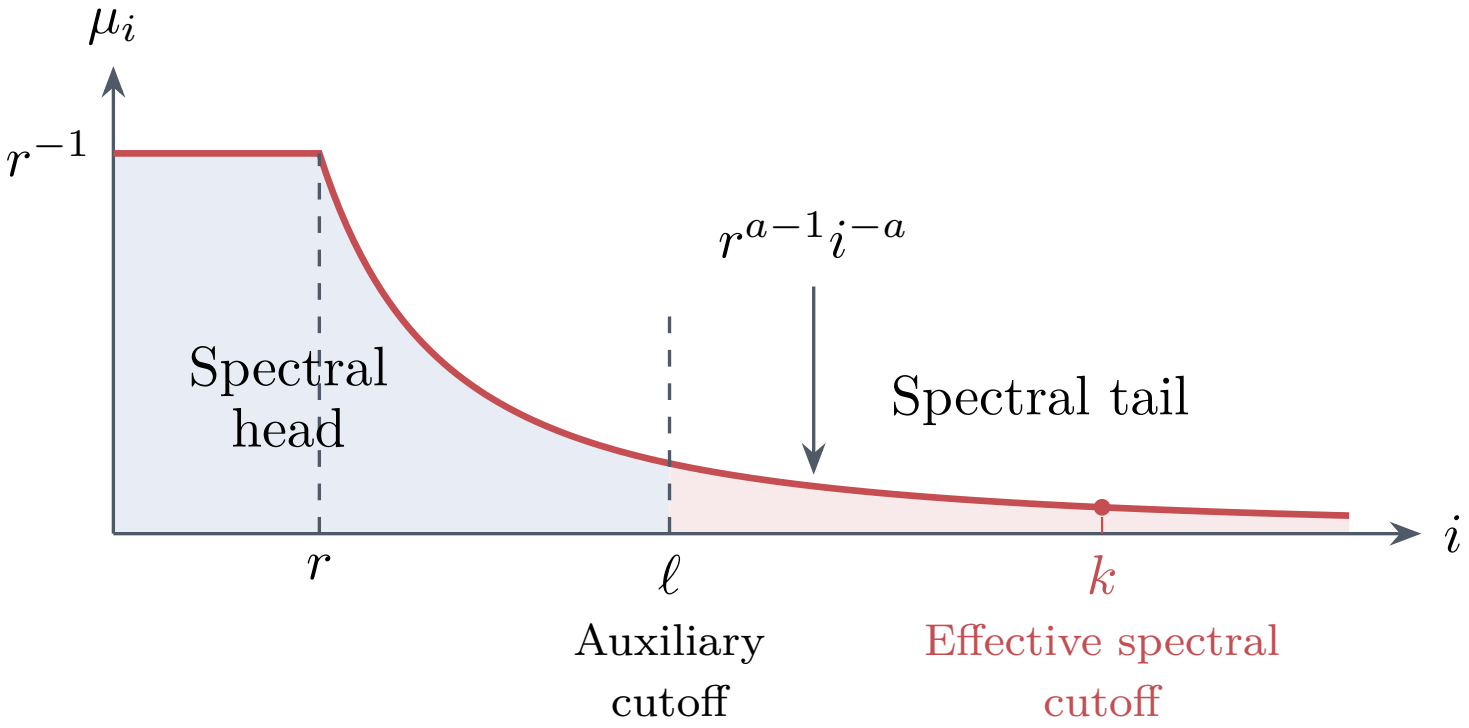

	\Needspace{8\baselineskip}
\begin{lemma}[Spectral shaping]\label{lem:preconditioner}
		Under Assumptions~\ref{ass:covariates} and~\ref{ass:spectrum}, let $1\le r\le d/2$, $M\ge C_{\mathrm{pil}}r$, and $\lambda=\max\{1,c_+/(a-1)\}r^{-a}$.
		Algorithm~\ref{alg:preconditioner} returns $\mathbf P=\alpha\mathbf I+\mathbf D$ with $\alpha>0$ and $\operatorname{rank}(\mathbf D)\le2r$.
		With probability at least $1-\mathrm e^{-cM}$, $\mathbf G=\mathbf P^{1/2}\mathbf H\mathbf P^{1/2}$ satisfies
		\[
		\tr\mathbf G\le C,\qquad
		\mu_i(\mathbf G)\le\frac Cr\min\{1,(r/i)^a\}.
		\]
		The constants depend only on the class parameters.
	\end{lemma}
Figure~\ref{fig:preconditioned-spectrum} illustrates the resulting spectral envelope. The auxiliary cutoff $\ell$ and the effective spectral cutoff $k$ are used below to explain noise control and the bias--variance trade-off.

	\par

	Using this preconditioner, Algorithm~\ref{alg:preconditioned} applies the two-state momentum recursion to the remaining observations, with the rank and sample allocation specified in Theorem~\ref{thm:main-upper}.

	\begin{algorithm}[!htbp]
		\caption{Streaming preconditioned momentum SGD}\label{alg:preconditioned}
		\begin{algorithmic}[1]
			\REQUIRE Observations $(\mathbf x_t,y_t)_{t<N}$; rank budget $m\ge0$; training half-length $n\ge1$ with $2n<N$; parameters $\delta,c,q$; class parameters $a,b,c_+$.
			\IF{$\rho=0$ or $m<2$}
			\STATE Run Algorithm~\ref{alg:asgd} and return its output.
			\ENDIF
			\STATE Set $M=N-2n$ and $r=\lfloor\min\{m/2,n^\rho\}\rfloor$.
			\STATE Compute $\mathbf P$ using Algorithm~\ref{alg:preconditioner} on the first $M$ covariates with $r$ and $\lambda=\max\{1,c_+/(a-1)\}r^{-a}$.
			\STATE Initialize $\mathbf{u}_0=\mathbf{w}_0=\mathbf{0}$ and $\mathbf{s}=\mathbf{0}$.
			\FOR{$t=0,\ldots,2n-1$}
			\IF{$t\ge n$}
			\STATE $\mathbf{s}\gets \mathbf{s}+\mathbf{w}_t$.
			\ENDIF
			\STATE $\mathbf{d}_t\gets \mathbf{P}\widehat{\nabla} f(\mathbf{u}_t)$.
			\STATE $\mathbf{w}_{t+1}\gets\mathbf{u}_t-\delta \mathbf{d}_t$.
			\STATE $\mathbf{u}_{t+1}\gets\mathbf{u}_t+c(\mathbf{u}_t-\mathbf{w}_t)-q\mathbf{d}_t$.
			\ENDFOR
			\RETURN $\bar{\mathbf{w}}_n=\mathbf{s}/n$.
		\end{algorithmic}
	\end{algorithm}
	\begin{remark}[Query access, memory consumption and computational complexity]\label{rem:oracle-queries}
		Algorithm~\ref{alg:preconditioned} can be implemented entirely through function values and gradients of the same sample loss, without explicit access to $(\mathbf{x},y)$, with $\mathcal{O}(N)$ queries in total.
		Appendix~\ref{app:oracle-equivalence} gives the equivalent formulation.
		In the preconditioned branch, the peak working space is $\mathcal{O}(dm)$ and the required compute is of the order $\mathcal{O}(Ndm)$. In practical training scenarios, additional structure may make spectral information cheaper to represent and use. For instance,
		K-FAC exploits Kronecker-factored curvature, while Shampoo and SOAP use matrix or tensor structure to implement preconditioning efficiently \citep{martens2015,gupta2018,vyas2024}. These approaches motivate structure-aware implementations that reduce the computational and storage costs of spectral shaping while preserving its statistical benefits.
	\end{remark}
	Theorem \ref{thm:main-upper} demonstrates the optimality of Algorithm \ref{alg:preconditioned}.
	
	\Needspace{4\baselineskip}
	
\begin{theorem}[Optimality of preconditioned ASGD]\label{thm:main-upper}
Under Assumptions~\ref{ass:covariates}--\ref{ass:spectrum}, let
\[
\nu=\frac{2a-1}{a^2},\qquad
\rho=\left[\frac{1/b-\nu}{1-\nu}\right]_+,
\]
and write $\bar N=N/\log(e+\min\{m,N\})$.
There exist constants $C,N_*,D_*>0$, depending only on the class parameters, such that for $N\ge N_*$, $d\ge D_*N^{1/b}$, and every integer $m\ge0$, the sample allocation $n$ and parameters $\delta,c,q$ can be chosen so that Algorithm~\ref{alg:preconditioned} satisfies
		\begin{equation}\label{eq:main-upper}
\sup_{\D\in\mathcal P_d}\E_\D\mathcal E(\bar{\mathbf w}_n)
\le C\Bigl\{\bar N^{-(b-1)/b} 
+\bar N^{-\nu(b-1)}(m+1)^{-(1-\nu)(b-1)}\Bigr\}.
\end{equation}
In the preconditioned branch, one may choose $n\asymp\bar N$, with $M=N-2n$; otherwise Algorithm~\ref{alg:asgd} uses the full sample budget.

		In particular, $m+1\ge N^\rho$ suffices to attain the statistically \emph{optimal} polynomial rate $N^{-(b-1)/b}$. Explicit parameter choices are given in Appendix~\ref{app:pc-parameters}.
		
	\end{theorem}

	The first term in \eqref{eq:main-upper} gives the statistical-rate contribution, while the second describes how momentum and stored spectral information jointly control the remaining error. When $m=\mathcal O(1)$, this bound recovers the ASGD upper bound in Theorem~\ref{thm:prelim-upper}.
	
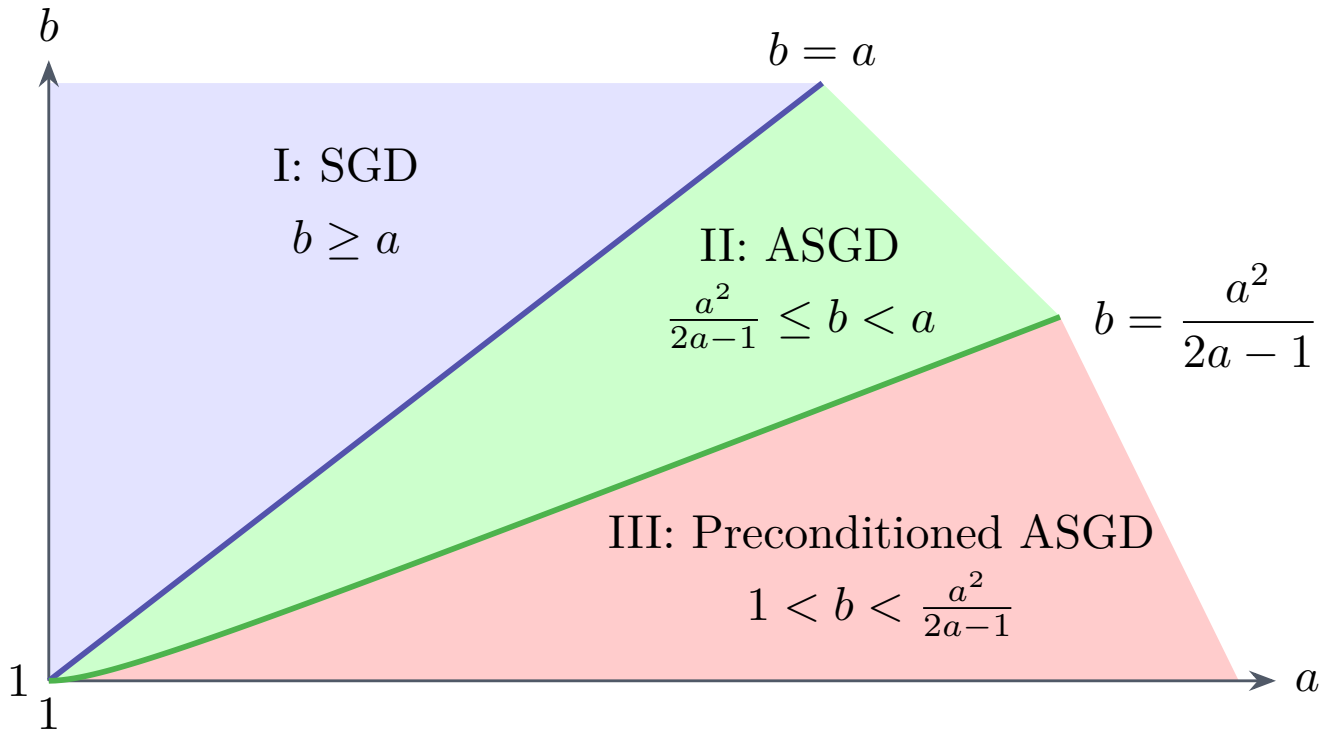
\begin{figure}[t]
		\centering
		\begin{minipage}{.675\linewidth}
\centering
\def\phaseDiagramXUnit{1.10cm}
\def\phaseDiagramIIIHeadingY{2.30}
\providecommand{\phaseDiagramXUnit}{.9cm}
\providecommand{\phaseDiagramIIIHeadingY}{2.10}
\resizebox{.80\linewidth}{!}{%
\begin{tikzpicture}[x=\phaseDiagramXUnit,y=.85cm,>=Stealth,font=\fontsize{10}{11}\selectfont]
\fill[blue!11] (1,1)--(1,6.2)--(6.2,6.2)--cycle;
\fill[green!20] (1,1)--(6.2,6.2)--(7.8,{7.8^2/(2*7.8-1)})
 --plot[domain=7.8:1,samples=160] (\x,{\x^2/(2*\x-1)})--cycle;
\fill[red!20] (1,1)--plot[domain=1:7.8,samples=160] (\x,{\x^2/(2*\x-1)})--(9,1)--cycle;
\draw[papergray,line width=.6pt,->] (1,1)--(9.25,1) node[right,black] {$a$};
\draw[papergray,line width=.6pt,->] (1,1)--(1,6.4) node[above,black] {$b$};
\draw[line width=1.2pt,blue!35!gray] (1,1)--(6.2,6.2);
\draw[line width=1.2pt,green!40!gray] plot[domain=1:7.8,samples=160] (\x,{\x^2/(2*\x-1)});
\node[below] at (1,1) {$1$};
\node[left] at (1,1) {$1$};
\node[above] at (6.2,6.2) {$b=a$};
\node[right] at (7.9,{7.8^2/(2*7.8-1)}) {$b=\dfrac{a^2}{2a-1}$};
\node[align=center] at (3,5.15) {I: SGD\\[4pt]$b\ge a$};
\node[align=center] at (6.05,4.4) {II: ASGD\\[4pt]$\tfrac{a^2}{2a-1}\le b<a$};
\node[font=\small] at (6.6,\phaseDiagramIIIHeadingY) {III: Preconditioned ASGD};
\node[font=\small] at (6.6,1.65) {$1<b<\tfrac{a^2}{2a-1}$};
\end{tikzpicture}%
}
\end{minipage}
		\caption{Statistically optimal constructions under Assumptions~\ref{ass:covariates}--\ref{ass:spectrum}.
			Region I admits SGD, Region II admits ASGD, and Region III admits preconditioned ASGD with $m+1\gtrsim N^{\rho(a,b)}$.
			Here $\rho(a,b):=[(a^2/b-(2a-1))/(a-1)^2]_+$.
			The boundaries $b=a$ and $b=a^2/(2a-1)$ belong to Regions I and II, respectively; the domain is $a,b>1$.}
		\label{fig:phase-diagram}
	\end{figure}

	Comparing Theorems~\ref{thm:prelim-upper} and~\ref{thm:main-upper} with Theorem~\ref{thm:statistical-lower} gives the phase diagram in Figure~\ref{fig:phase-diagram}. The diagram shows that SGD, ASGD, and ASGD with preconditioning achieve statistical optimality for progressively rougher targets, with P-ASGD attaining the optimal rate $N^{-(b-1)/b}$, up to logarithmic factors, across all spectral and source regimes $a,b>1$.

	\paragraph{Regions I and II: the implicit regularization of SGD and the bias-variance trade-off of momentum.}
SGD regularizes learning through its spectral dynamics: directions with larger eigenvalues are learned earlier, while finite training suppresses the slowly learned tail \citep{dieuleveut2016,zou2021,wu2022}.
In Region I ($b\ge a$), this implicit regularization already attains the optimal statistical rate.
Momentum accelerates bias reduction in low-curvature directions, but its benefit depends on controlling the accompanying noise amplification.
\citet{jain2018} established such noise-robust acceleration for least squares, and \citet{li2024asgd} characterized the resulting spectral bias--variance trade-off in overparameterized regression.
Theorem~\ref{thm:prelim-upper} translates this trade-off into statistical optimality throughout Region II ($a^2/(2a-1)\le b<a$).
\citet{zhang2024} also demonstrated an enlarged optimality region for momentum under a global gradient-noise bound; here the analysis accounts for the iterate-dependent noise of sampled least-squares gradients.

\paragraph{Region III: optimal learning through preconditioning.}
In Region III ($1<b<a^2/(2a-1)$), the unpreconditioned ASGD bound remains bias-dominated: the rapidly decaying spectrum limits how many statistically relevant directions can be learned within the available horizon. Theorem~\ref{thm:main-upper} shows that combining preconditioning with momentum attains the statistical benchmark throughout this remaining region.

The role of preconditioning can be understood through the effective spectral cutoff $k$, which describes the range of directions learned by the recursion. The resulting risk bound has the familiar form
\begin{equation}\label{eq:bias-variance-decomposition}
    \E\mathcal E(\bar{\mathbf w}_n)
    \lesssim \underbrace{k^{1-b}}_{\text{bias}}
    +\underbrace{\frac{k}{n}}_{\text{variance}},
\end{equation}
with the optimal balance at $k\asymp n^{1/b}$ \citep{zou2021,wu2022}.
Momentum accelerates learning in low-curvature directions, but increasing its gain also amplifies stochastic fluctuations.
For the unpreconditioned construction, this constraint yields $k\asymp n^\nu$, where $\nu=(2a-1)/a^2<1/b$, leaving substantial target energy unlearned.

Preconditioning changes this constraint by flattening the spectral head and increasing the curvature of the tail relative to the leading directions, as illustrated in Figure~\ref{fig:preconditioned-spectrum}.
Let $\delta$ be the baseline stepsize, $h=1-c$ the momentum forgetting rate, and $\eta=(q-\delta)/h$ the additional effective stepsize accumulated through momentum.
The cumulative noise amplification is measured by
\[
\begin{gathered}
J:=\sum_{i=1}^{d}\mu_i^2\sum_{j=0}^{\infty}\phi_j(\mu_i)^2,\\[3pt]
\phi_j(\mu)=
\begin{pmatrix}1&0\end{pmatrix}
\begin{pmatrix}
1+c-q\mu&-c\\
1-\delta\mu&0
\end{pmatrix}^{\!j}
\begin{pmatrix}q\\\delta\end{pmatrix},
\end{gathered}
\]
where $\mu_i$ are the eigenvalues of $\mathbf G$ (defined in Lemma \ref{lem:preconditioner}), and $\phi_j(\mu_i)$ is the query-error response to a unit gradient-noise innovation after $j$ subsequent transitions. Thus, $J$ is a covariance-weighted squared $\mathcal H_2$ norm \citep{dullerud2000}.
Following the spectral splitting approach of \citet{li2024asgd}, an auxiliary cutoff $\ell$ gives
\begin{equation}\label{eq:main-noise-feedback}
 J\lesssim
 \underbrace{\delta}_{\mathclap{\text{baseline noise}}}
 \quad+\quad\underbrace{\frac{h\eta}{\delta}\ell}_{\mathclap{\text{spectral head}}}
 \quad+\quad\underbrace{\eta(r/\ell)^{a-1}}_{\mathclap{\text{spectral tail}}}.
\end{equation}
The head term captures the cost of injecting momentum into the leading directions, while the tail term captures the accumulated contribution of the remaining spectrum.

This balance permits $\delta\asymp1$, $h\asymp n^{-1}$, and $q-\delta\asymp(nr^{a-1})^{-1/a}$.
Together with the spectral shaping in Lemma~\ref{lem:preconditioner}, these scales give
\begin{equation}\label{eq:main-effective-cutoff}
 k\asymp(n\eta r^{a-1})^{1/a}\asymp n^\nu r^{1-\nu}.
\end{equation}
Thus, stored spectral information allows momentum to reduce bias across more directions while retaining variance of order $k/n$.
Taking $r\asymp n^\rho$ reaches the statistical cutoff $n^{1/b}$, yielding sample complexity $\widetilde{\mathcal O}(\epsilon^{-b/(b-1)})$ for target excess risk $\epsilon$. This also explains the increasing storage requirement: sustaining the optimal balance over longer training horizons calls for retaining more spectral directions, linking the generalization benefit of preconditioning to the available memory.


\subsection{Lower Bound for Spectral Storage}\label{sec:main-lower}
We now characterize the spectral budget needed to attain the optimal sample rate.
Let $\mathcal C_m$ be the class defined in Appendix~\ref{app:class-coverage}: momentum methods with a fixed preconditioner $\mathbf P$ satisfying $\operatorname{rank}(\mathbf P-\alpha\mathbf I)\le m$, nonincreasing stepsizes, and convex output averaging.
The class contains the proposed construction and standard momentum specializations. Algorithm mappings are also given in the appendix.

\Needspace{7\baselineskip}
	\begin{samepage}
\begin{theorem}[Rank requirement for optimal sample complexity]\label{thm:rank-lower}
		Suppose $1<b<a^2/(2a-1)$. There exist constants $C_{\rm low},N_*,D_*>0$, depending only on the class parameters, such that for $N\ge N_*$, $d\ge D_*N^{1/b}$, and every integer $m\ge0$,
		\begin{equation}\label{eq:rank-lower}
		\mathfrak R_{N,m}:=\inf_{\mathcal A\in\mathcal C_m}
		\sup_{\D\in\mathcal P_d}\E_\D\mathcal E(\widehat{\mathbf w}_{\mathcal A}) 
		\ge C_{\rm low}\Bigl\{N^{-(b-1)/b}+\frac{N^{-\nu(b-1)}(m+1)^{-(1-\nu)(b-1)}}
		{[\log(eN)]^{(b-1)/a^2}}\Bigr\}.
\end{equation}
		The bound holds even when $\mathbf H$ is available for selecting the preconditioner and algorithm parameters.
	\end{theorem}
\end{samepage}
	\par
	
Together with Theorem~\ref{thm:main-upper}, this identifies $\rho(a,b)$ as the optimal polynomial rank exponent for sample-optimal learning in $\mathcal C_m$; the proof and a further bit-memory consequence appear in Appendix~\ref{app:rank-lower}.

\FloatBarrier
\section{Experiments}\label{sec:simulations}
\subsection{Simulations}
We first test the predicted convergence rates and their dependence on spectral storage in synthetic linear regression with prescribed covariance and target decay.. We set $d=2048$, $\mathbf H=\operatorname{diag}(i^{-a})$, and $w_*^{(i)}=i^{(a-b)/2}$, with independent scaled Rademacher covariates and standard Gaussian label noise. We compare tail-averaged SGD, ASGD, and preconditioned ASGD (P-ASGD) across the three regions of Figure~\ref{fig:phase-diagram}. The sample budget $N$ includes covariance estimation and training; Appendix~\ref{app:experiments} gives the detailed settings.

\begin{figure}[!htbp]
    \centering
    \includegraphics[width=.48\textwidth]{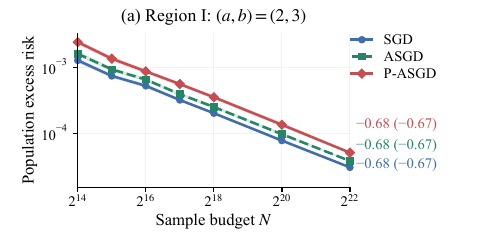}\hspace{.04\textwidth}%
    \includegraphics[width=.48\textwidth]{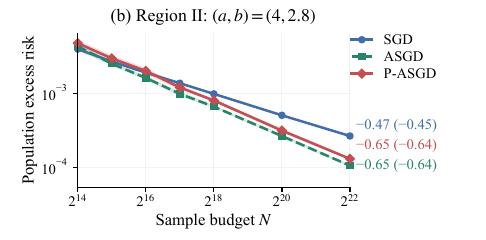}
    \par\vspace{2pt}
    \includegraphics[width=.48\textwidth]{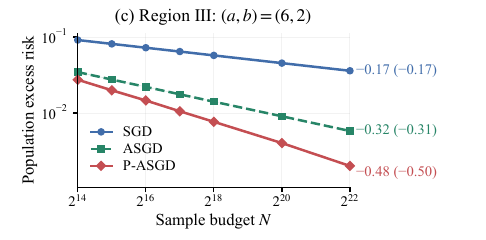}\hspace{.04\textwidth}%
    \includegraphics[width=.48\textwidth]{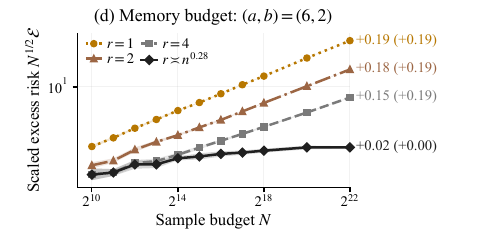}
    \caption{Synthetic linear regression: (a)--(c) generalization across the three regimes; (d) memory dependence in Region III, $(a,b)=(6,2)$. Endpoint labels give fitted slopes over the last five budgets, with theoretical exponents in parentheses; panel (d) reports scaled-risk slopes. P-ASGD uses $r=1$ in Regions I--II and $r\asymp n^{0.28}$ in Region III. In (d), increasing rank as $r\asymp n^{7/25}$ keeps $N^{1/2}\mathcal E$ nearly constant, while fixed-rank curves rise. The stored rank is $m=2r$, and sample budgets include the pilot. Curves average 24 seeds with pointwise 95\% bootstrap intervals; settings appear in Appendix~\ref{app:experiments}.}
    \label{fig:experiment-regions}
\end{figure}

\textbf{Generalization across spectral regimes.} Figure~\ref{fig:experiment-regions}(a)--(c) shows how the benefit of momentum and preconditioning changes across the three regions. In Region I, $(a,b)=(2,3)$, all methods approach the statistical slope $-2/3$, consistent with SGD already being optimal. In Region II, $(4,2.8)$, momentum improves the fitted slope from $-0.47$ for SGD to $-0.65$ for ASGD; P-ASGD attains $-0.65$. These values agree closely with the respective theoretical exponents $-0.45$, $-0.64$, and $-0.64$.

The benefit of preconditioning is clearest in Region III, $(6,2)$, where the spectrum decays faster. SGD and ASGD have slopes $-0.17$ and $-0.32$, while P-ASGD reaches $-0.48$, close to the statistical exponent $-1/2$. Thus, combining preconditioning with momentum enables faster learning in this difficult spectral regime.

\textbf{Memory and excess risk.} Figure~\ref{fig:experiment-regions}(d) isolates the role of rank in Region III by plotting the scaled risk $N^{1/2}\mathcal E$, which would remain constant at the statistical rate. For fixed ranks $r=1,2,4$, this quantity increases with fitted slopes $0.19,0.18,0.15$ through $N=2^{22}$. In contrast, choosing $r\asymp n^{0.28}$ keeps it nearly constant, with slope $0.02$. Increasing spectral storage therefore allows the generalization benefit of preconditioning to persist over longer training horizons.

\subsection{Pixel Regression on BSDS500}\label{sec:bsds500}
We next examine these effects on image data, using six BSDS500 images for evaluation and two for calibration \citep{arbelaez2011}. The task is to predict RGB intensities from normalized pixel coordinates, with 8192 held-out pixels per image. A width-2048 two-layer ReLU-cubed network supplies fixed tangent features at initialization. Writing $\mathbf J_0$ for the network Jacobian at initialization, training the predictor $0.5+\mathbf J_0\mathbf u$ from $\mathbf u_0=0$ is then a linear regression problem with $d=6144$ parameters per channel. Appendix~\ref{app:bsds500} describes the features, calibration, and training settings.

\begin{figure}[!htbp]
    \centering
    \includegraphics[width=\textwidth]{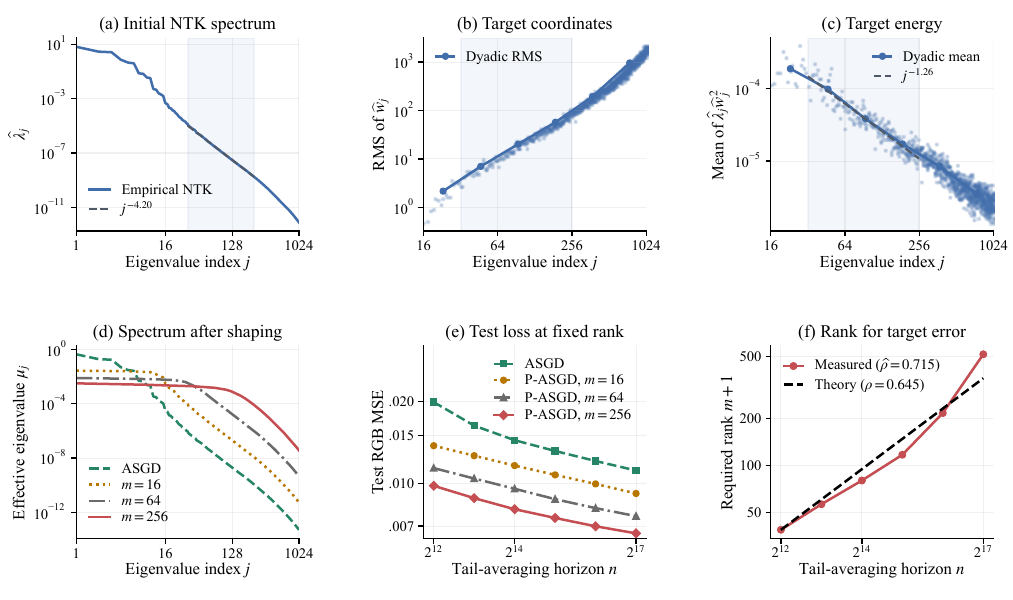}
    \caption{BSDS500 pixel regression. (a)--(c) Empirical NTK eigenvalues, RMS target coordinates, and prediction energies; shaded windows mark the fitting range (indices 32--255) for the spectral and source exponents $a$ and $b$. (d) Spectral shaping. (e) Test RGB MSE over six images and six paired seeds. (f) Interpolated rank for target error proportional to $n^{-0.206}$, versus the anchored theoretical reference $n^{0.645}$. Each run uses $2n$ training updates and a pilot budget of $M=4096$, with total sample budget $N=M+2n$.}
    \label{fig:bsds500}
\end{figure}

\textbf{Spectral structure of the NTK.} We estimate the initialization NTK spectrum and project the centered RGB targets onto its eigenvectors. Figure~\ref{fig:bsds500}(a)--(c) displays the eigenvalues $\widehat\lambda_j$, target coordinates $\widehat w_j$, and prediction energies $\widehat\lambda_j\widehat w_j^2$. Fits over indices 32--255 give $a\approx4.20$ and $b\approx1.26$, placing this empirical spectral window in Region III. The coexistence of rapidly decaying eigenvalues and substantial target energy in low-curvature directions suggests that preconditioning can improve learning beyond momentum alone.

\textbf{Preconditioning and generalization.} Figure~\ref{fig:bsds500}(d)--(e) compares ASGD with P-ASGD at ranks $m=16,64,256$. Both methods use matched training horizons and total sample budgets $N=4096+2n$. Larger ranks flatten a broader spectral head and yield lower test errors. At the longest horizon, $m=256$ reduces mean squared error by $41\%$ relative to ASGD. This links the observed generalization improvement to the spectral reshaping central to our analysis.

\textbf{Memory and training horizon.} Finally, we measure the rank needed to track a calibrated error target decaying as $n^{-(b-1)/b}$. In Figure~\ref{fig:bsds500}(f), the interpolated rank rises from about 38 to 513 as $n$ increases from $2^{12}$ to $2^{17}$. Its fitted growth exponent is $0.715$, compared with the spectral prediction $\rho(a,b)\approx0.645$. Together with the synthetic experiment, this trend supports the need to retain more spectral information as training proceeds to higher accuracy.

\FloatBarrier
\section{Conclusion}
In this work, we establish that preconditioning and momentum enable SGD to attain optimal sample complexity under standard power-law decay assumptions on the covariate spectrum and target coefficients. We also prove the optimality of its memory requirement in specific scenarios. These findings provide a statistical foundation for the preconditioning technique in practical training.

	\clearpage
	\section*{AI Use Statement}
	\textit{Generative AI assisted with research organization, literature retrieval, mathematical derivation,
		manuscript drafting, LaTeX preparation, numerical identity checks, and a separate adversarial review of this draft. It did not generate the reported training measurements.}
	
	\section*{Impact Statement}
	This work provides a theoretical foundation for combining preconditioning and momentum to achieve statistically optimal learning in linear regression. By clarifying how spectral structure and available memory govern sample efficiency, our results may inform the design of learning algorithms that use data and storage more effectively. 
	
	\bibliography{references}
	\bibliographystyle{plainnat}

	\appendix
	\clearpage
	\section{Proofs of the preliminary results}\label{app:prelim-proofs}
Throughout the proofs, $C_{\mathrm u}>0$ and $c_{\mathrm l}>0$ denote generic upper- and lower-bound constants, respectively, whose values may change between occurrences. They depend only on the class parameters, except in Appendix~\ref{app:bit-memory}, where they may also depend on $C_{\rm risk}$, $\chi$, and $s_0$. The notation $A\asymp B$ means $c_{\mathrm l}B\le A\le C_{\mathrm u}B$.

	We first prove the statistical benchmark by coordinatewise testing.
	For the upper bounds, we establish the moment and spectral estimates used throughout the analysis, then treat SGD and momentum in turn.
	The momentum argument separates the deterministic response, stochastic feedback, and variance of the tail average; these same estimates will be applied to the preconditioned problem in Appendix~\ref{app:preconditioning}.
	All implicit constants depend only on the class parameters unless stated otherwise.
	\subsection{Proof of the statistical lower bound}\label{app:lower}
	\begin{proof}[Proof of Theorem~\ref{thm:statistical-lower}]
		\par\smallskip\noindent\textbf{Step 1: a Gaussian submodel.}\enspace
		Fix $c_0\in[c_-,c_+]$, let $\mathbf{H}=c_0\operatorname{diag}(i^{-a})_{i=1}^d$, and take
		$\mathbf{x}\sim\mathcal N(\mathbf{0},\mathbf{H})$ and $\varepsilon\sim\mathcal N(0,\sigma^2)$ independently.
		This submodel satisfies the covariate and noise assumptions, since Gaussian fourth moments satisfy the matrix bound with constant $3\le K_4$.
		For $\bm{\omega}\in\{-1,1\}^d$, choose $\mathbf{w}_{\bm{\omega}}$ through its prediction coordinates
		\[
		(\mathbf{H}^{1/2}\mathbf{w}_{\bm{\omega}})_i=\omega_i\Delta_i,
		\qquad \Delta_i^2=\frac1{16}\min\!\left\{Ai^{-b},\frac{\sigma^2}{N}\right\}.
		\]
		Every such target satisfies the source condition.
		Let $\mathbb P_{\bm{\omega}}$ denote the law of all $N$ observations.
		\par\smallskip\noindent\textbf{Step 2: testing neighboring targets.}\enspace
		If $\bm{\omega}$ and $\bm{\omega}'$ differ only in coordinate $i$, conditional Gaussian likelihoods give
		\[
		D_{\mathrm{KL}}(\mathbb P_{\bm{\omega}}\Vert\mathbb P_{\bm{\omega}'})
		=\frac{N}{2\sigma^2}\norm{\mathbf{w}_{\bm{\omega}}-\mathbf{w}_{\bm{\omega}'}}_{\mathbf{H}}^2
		=\frac{2N\Delta_i^2}{\sigma^2}\le\frac18.
		\]
		Pinsker's inequality implies that the total variation distance is at most $1/4$.
		Given an estimator $\widehat{\mathbf{w}}_N$, estimate $\omega_i$ by the sign of $(\mathbf{H}^{1/2}\widehat{\mathbf{w}}_N)_i$, breaking ties arbitrarily.
		An incorrect sign incurs squared error at least $\Delta_i^2$ in coordinate $i$.
		For each pair of neighboring targets, the sum of their sign-error probabilities is at least $3/4$.
		Averaging over the hypercube therefore gives
		\[
		2^{-d}\sum_{\bm{\omega}}\E_{\bm{\omega}}\mathcal E(\widehat{\mathbf{w}}_N)
		\ge\frac12\sum_{i=1}^d\Delta_i^2\frac38
		=\frac3{256}\sum_{i=1}^d\min\!\left\{Ai^{-b},\frac{\sigma^2}{N}\right\}.
		\]
		Taking the infimum over estimators proves \eqref{eq:prelim-lower}; the argument also allows independent algorithmic~randomization.
		\par\smallskip\noindent\textbf{Step 3: the high-dimensional rate.}\enspace
		For the rate statement, put $j=\lfloor(AN/\sigma^2)^{1/b}\rfloor$.
		For sufficiently large $N$ and $D_*$, the dimension condition ensures $1\le j\le d$ and $j\ge c_{\mathrm l}\,(AN/\sigma^2)^{1/b}$.
		Each of the first $j$ summands equals $\sigma^2/N$, giving \eqref{eq:prelim-statistical-rate}.
	\end{proof}
	
	\subsection{Moment bounds and spectral sums}\label{app:moments}
	We use the class-dependent constants
	\[
	\kappa=K_4,\qquad
	H_0=c_+\left(1+\frac1{a-1}\right),\qquad
	B_0=A\left(1+\frac1{b-1}\right).
	\]
	The spectral assumptions imply $\tr \mathbf{H}\le H_0$ and $\norm{\mathbf{w}_*}_{\mathbf{H}}^2\le B_0$.
	\begin{lemma}[Fourth moments and gradient noise]\label{lem:app-moments}
		Under Assumptions~\ref{ass:covariates} and~\ref{ass:noise}, every positive semidefinite matrix $\mathbf{C}$ satisfies
		\begin{equation}\label{eq:app-fourth}
			\E[\mathbf{x}\mathbf{x}^\top \mathbf{C}\mathbf{x}\mathbf{x}^\top]\preceq\kappa\tr(\mathbf{H}\mathbf{C})\mathbf{H}.
		\end{equation}
		For an $\mathcal F_t$-measurable query $\mathbf{z}_t$, let
		$\bm{\xi}_t=\nabla f(\mathbf{z}_t)-\widehat{\nabla}f(\mathbf{z}_t)$.
		Then
		\begin{equation}\label{eq:app-noise}
			\begin{aligned}
				\E[\bm{\xi}_t\mid\mathcal F_t]&=\mathbf 0,\\
				\E[\bm{\xi}_t\bm{\xi}_t^\top\mid\mathcal F_t]
				&\preceq\bigl(\kappa\norm{\mathbf{z}_t-\mathbf{w}_*}_{\mathbf{H}}^2+\sigma^2\bigr)\mathbf{H}.
			\end{aligned}
		\end{equation}
	\end{lemma}
	\begin{proof}
		Equation~\eqref{eq:app-fourth} is Assumption~\ref{ass:covariates} with $\kappa=K_4$.
		Taking $\mathbf A=\mathbf v\mathbf v^\top$ and testing the matrix inequality against $\mathbf v$ also gives
		\[
		\E(\mathbf v^\top\mathbf x)^4
		\le\kappa(\mathbf v^\top\mathbf H\mathbf v)^2.
		\]
		Conversely, this directional bound implies \eqref{eq:app-fourth} by a spectral decomposition of $\mathbf C$ and Cauchy--Schwarz.
		For $\mathbf{e}=\mathbf{z}_t-\mathbf{w}_*$, the gradient innovation is
		\[
		\bm{\xi}_t=(\mathbf{H}-\mathbf{x}_t\mathbf{x}_t^\top)\mathbf{e}+\varepsilon_t\mathbf{x}_t.
		\]
		Independence of the next observation gives conditional mean zero.
		Conditional centering of $\varepsilon_t$ eliminates the cross terms, and
		\[
		\E[\bm{\xi}_t\bm{\xi}_t^\top\mid\mathcal F_t]
		=\E[\mathbf{x}\mathbf{x}^\top \mathbf{e}\mathbf{e}^\top \mathbf{x}\mathbf{x}^\top]-\mathbf{H}\mathbf{e}\mathbf{e}^\top \mathbf{H}+\bm{\Sigma}_\varepsilon
		\preceq(\kappa\norm{\mathbf{e}}_{\mathbf{H}}^2+\sigma^2)\mathbf{H}.
		\]
		This proves \eqref{eq:app-noise}.
		These bounds also establish square integrability of each finite iterate by~induction.
	\end{proof}
	
	The next lemma converts spectral filters into the power laws appearing in the main results.
	\begin{lemma}[Spectral sums]\label{lem:app-spectral-sums}
		Under Assumption~\ref{ass:spectrum}, for every $\tau\ge1$,
		\begin{align}
			\sum_{i=1}^d\lambda_i(w_*^{(i)})^2\mathrm{e}^{-2\tau\lambda_i}
			&\le C_{\mathrm u}\, \tau^{-(b-1)/a}, && b>1,\label{eq:app-expsum}\\
			\sum_{i=1}^d\frac{\lambda_i(w_*^{(i)})^2}{1+\tau\lambda_i}
			&\le C_{\mathrm u}\, \tau^{-(b-1)/a}, &&1<b<a+1,\label{eq:app-resolventsum}\\
			\sum_{i=1}^d\min\{1,(\tau\lambda_i)^2\}
			&\le C_{\mathrm u}\, \tau^{1/a}.\label{eq:app-variancesum}
		\end{align}
		All bounds are uniform in $d$.
	\end{lemma}
	\begin{proof}
		To verify them, extend the upper bounds on the summands to all $i\ge1$ and split the sum at $j=\lceil \tau^{1/a}\rceil$.
		For \eqref{eq:app-expsum}, the head summands satisfy
		$i^{-b}\mathrm{e}^{-2c_-\tau i^{-a}}\le C_{\mathrm u}\, \tau^{-b/a}$, while the tail sums to $\mathcal{O}(j^{1-b})$.
		For \eqref{eq:app-resolventsum}, the head is bounded by
		$C\tau^{-1}\sum_{i\le j}i^{a-b}\le C_{\mathrm u}\, \tau^{-1}j^{a-b+1}$; this uses $b<a+1$.
		For \eqref{eq:app-variancesum}, the head contributes at most $j$ and the tail at most $C\tau^2j^{1-2a}$.
	\end{proof}
	
	\subsection{The SGD upper bound}\label{app:sgd}
	\begin{proof}[Proof of \eqref{eq:prelim-sgd}]
		\par\smallskip\noindent\textbf{Step 1: stability of the stochastic recursion.}\enspace
		Take $c=0$, $q=\delta=\alpha$ in Algorithm~\ref{alg:asgd}, so $\mathbf{u}_t=\mathbf{w}_t$.
		Choose
		\begin{equation}\label{eq:app-sgd-parameters}
			\alpha=\alpha_*\min\{1,n^{a/b-1}\},\qquad
			0<\alpha_*\le\min\{1,(8\kappa H_0)^{-1}\}.
		\end{equation}
		Let $\mathbf{D}=\mathbf{I}-\alpha \mathbf{H}$, $\mathbf{e}_t=\mathbf{w}_t-\mathbf{w}_*$, and use \eqref{eq:app-noise} with $\mathbf{z}_t=\mathbf{w}_t$.
		The recursion becomes $\mathbf{e}_{t+1}=\mathbf{D}\mathbf{e}_t+\alpha\bm{\xi}_t$.
		Since deterministic transforms of martingale differences at distinct times are orthogonal in expectation, $r_t=\E\norm{\mathbf{e}_t}_{\mathbf{H}}^2$ satisfies
		\[
		r_t\le B_0+\sum_{s<t}K_{t-1-s}(\kappa r_s+\sigma^2),
		\qquad K_j=\alpha^2\tr(\mathbf{H}^2\mathbf{D}^{2j}).
		\]
		As $0\le\alpha\lambda_i\le1/8$, the kernel mass obeys
		\[
		\mathfrak q:=\sum_{j\ge0}K_j
		=\alpha\sum_i\frac{\lambda_i}{2-\alpha\lambda_i}
		\le\frac8{15}\alpha\tr \mathbf{H}\le\frac1{15\kappa}.
		\]
		Induction yields
		$r_t\le(B_0+\mathfrak q\sigma^2)/(1-\kappa \mathfrak q)\le2B_0+\sigma^2/\kappa$.
		In particular, $\E[\bm{\xi}_t\bm{\xi}_t^\top]\preceq V_0\mathbf{H}$, where $V_0=2\kappa B_0+2\sigma^2$.
		
		\par\smallskip\noindent\textbf{Step 2: bias and variance of the tail average.}\enspace
		In eigendirection $i$, the mean error of the tail average has absolute value at most
		$|w_*^{(i)}|\mathrm{e}^{-n\alpha\lambda_i}$.
		The coefficient of innovation $\bm{\xi}_s$ in that average is the spectral function
		\[
		d_s(\lambda)=\frac\alpha n
		\sum_{\substack{n\le t\le2n-1\\s<t}}(1-\alpha\lambda)^{t-1-s},
		\qquad |d_s(\lambda)|\le\min\{\alpha,(n\lambda)^{-1}\}.
		\]
		There are fewer than $2n$ such innovations, including those before the averaging window.
		Orthogonality and the covariance bound give
		\begin{equation}\label{eq:app-sgd-spectral}
			\E\mathcal E(\bar{\mathbf{w}}_n)
			\le\frac12\sum_i\lambda_i(w_*^{(i)})^2\mathrm{e}^{-2n\alpha\lambda_i}
			+\frac{V_0}{n}\sum_i\min\{1,(n\alpha\lambda_i)^2\}.
		\end{equation}
		\par\smallskip\noindent\textbf{Step 3: choosing the effective cutoff.}\enspace
		For sufficiently large $n$, \eqref{eq:app-expsum} and \eqref{eq:app-variancesum} imply
		\[
		\E\mathcal E(\bar{\mathbf{w}}_n)
		\le C_{\mathrm u}\left\{(n\alpha)^{-(b-1)/a}+\frac{(n\alpha)^{1/a}}n\right\}.
		\]
		If $b\ge a$, \eqref{eq:app-sgd-parameters} gives $n\alpha\asymp n^{a/b}$ and both terms have order $n^{-(b-1)/b}$.
		If $1<b<a$, then $n\alpha\asymp n$ and the variance is no larger than the bias.
		This proves \eqref{eq:prelim-sgd}, since $n\asymp N$.
	\end{proof}
	
	\subsection{A spectral bound for momentum}\label{app:momentum-filter}
	We now isolate the spectral estimate that is common to the unpreconditioned and preconditioned algorithms.
	Let $h=1-c$ denote the momentum forgetting rate and $\eta=(q-\delta)/h$ the additional effective stepsize accumulated by momentum.
	For exact constants it is convenient to use
	\[
	\gamma:=\delta+2\eta,\qquad q-c\delta=h(\delta+\eta).
	\]
	Thus $\eta$ retains its meaning as the additional stepsize generated by momentum; $\gamma$ is only an auxiliary parameter for the filter bounds.
	The lemma makes no source assumption, so it also applies after a change of coordinates.
	
	\begin{lemma}[Tail-averaged momentum]\label{lem:momentum-filter}
		Suppose \eqref{eq:app-fourth} and \eqref{eq:app-noise} hold, and $\norm{\mathbf{w}_*}_{\mathbf{H}}^2\le B_0$.
		Let $\psi\ge256\kappa$, $\ell\ge1$, and $0<\delta\le\gamma$.
		Suppose a set of spectral indices $\mathcal I$ satisfies
		\begin{equation}\label{eq:app-split}
			|\mathcal I|\le\ell,\qquad
			\delta\tr \mathbf{H}\le\frac1{2\psi},\qquad
			\gamma\sum_{i\notin\mathcal I}\lambda_i\le\frac1{2\psi}.
		\end{equation}
		Set
		\begin{equation}\label{eq:app-filter-parameters}
			\beta=\frac{\delta}{\psi\ell\gamma},\qquad
			c=\frac{1-\beta}{1+\beta},\qquad
			q=\frac{\delta+\beta\gamma}{1+\beta}.
		\end{equation}
		If $n\ge2$ and $n(1-c)\ge1$, the output of Algorithm~\ref{alg:asgd} satisfies
		\begin{equation}\label{eq:app-momentum-spectral}
			\begin{split}
				\E\norm{\bar{\mathbf{w}}_n-\mathbf{w}_*}_{\mathbf{H}}^2
				\le{}&1024\sum_i\frac{\lambda_i(w_*^{(i)})^2}{1+n\gamma\lambda_i}\\
				&+\frac{288V}{n}\sum_i\min\{1,(n\gamma\lambda_i)^2\},
				\qquad V=18\kappa B_0+2\sigma^2.
			\end{split}
		\end{equation}
	\end{lemma}
	
	\begin{proof}
		Write $h=1-c$ and $D_q=q-c\delta=h(\gamma+\delta)/2$.
		The parameter choices imply $c\ge1/2$, $\delta\le q\le2\delta$, and $\delta\lambda_i\le1/2$.
		Writing the two errors as a block vector gives the recursion
		\[
		\begin{bmatrix}\mathbf u_{t+1}-\mathbf w_*\\\mathbf w_{t+1}-\mathbf w_*\end{bmatrix}
		=\begin{bmatrix}(1+c)\mathbf I-q\mathbf H&-c\mathbf I\\
			\mathbf I-\delta\mathbf H&\mathbf 0\end{bmatrix}
		\begin{bmatrix}\mathbf u_t-\mathbf w_*\\\mathbf w_t-\mathbf w_*\end{bmatrix}
		+\begin{bmatrix}q\mathbf I\\\delta\mathbf I\end{bmatrix}\bm\xi_t.
		\]
		The deterministic block matrix diagonalizes along the eigendirections of $\mathbf H$.
		The innovations remain martingale differences; their covariance is controlled by the current query error through \eqref{eq:app-noise}.
		
		\par\smallskip\noindent\textbf{Step 1: the deterministic spectral response.}\enspace
		For a spectral value $\lambda$, define
		$a_\lambda=1+c-q\lambda$ and $b_\lambda=c(1-\delta\lambda)$.
		The scalar query response from equal initial errors is
		\[
		R_0=1,\quad R_1=1-q\lambda,\quad
		R_{t+2}=a_\lambda R_{t+1}-b_\lambda R_t,
		\qquad W_{t+1}=(1-\delta\lambda)R_t,
		\]
		where $W_0=1$ is the response of $\mathbf{w}_t$.
		The characteristic roots lie strictly inside the unit disk:
		$0<b_\lambda<1$, $a_\lambda>0$, and
		$1-a_\lambda+b_\lambda=D_q\lambda>0$.
		Let $F_0=0$, $F_1=1$, with the same second-order recurrence.
		For distinct real roots $0<r_-<r_+<1$,
		\[
		F_t=\frac{r_+^t-r_-^t}{r_+-r_-},\qquad
		R_t=r_+^t+(r_--c)F_t.
		\]
		If $r_-\le c$, use $c-r_-\le(r_+-r_-)+(1-r_+)$; if $r_->c$, use
		$r_--c\le r_-(1-r_+)$, which follows from $r_-r_+=b_\lambda\le c$.
		Together with $F_t\le t r_+^{t-1}$, these yield $|R_t|\le3$.
		For complex roots $r\mathrm{e}^{\pm\mathrm i\phi}$, $0<\phi<\pi/2$,
		\[
		F_t=r^{t-1}\frac{\sin(t\phi)}{\sin\phi},\qquad
		R_t=r^t\cos(t\phi)+(r\cos\phi-c)F_t.
		\]
		Here $|r-c|\le1-r$, $|\sin(t\phi)|\le t\sin\phi$, and
		$(1-\cos\phi)/\sin\phi\le1$, giving $|R_t|\le3$ again.
		Repeated roots follow by continuity. Consequently $|W_t|\le3$ as well.
		
		Put $g=1-a_\lambda+b_\lambda=D_q\lambda$ and $Z_t=F_{t+1}-b_\lambda F_t$.
		The same root expressions give
		\begin{equation}\label{eq:app-root-bounds}
			gF_t^2\le4,\qquad |Z_t|\le3,\qquad |F_t|\le2/h.
		\end{equation}
        For $gF_t^2$, real roots give $F_t\le(1-r_-)^{-1}$ and
        $g=(1-r_-)(1-r_+)$; complex roots give
        $g=(1-r)^2+2r(1-\cos\phi)$, so $gF_t^2\le1+2\le4$.
        The remaining bound on $F_t$ has a common proof for both cases. Order the roots by modulus, so that
        $|r_-|^2\le|r_-r_+|=b_\lambda\le c$. For $t\ge1$,
        \[
        |F_t|=\left|\sum_{j=0}^{t-1}r_-^j r_+^{t-1-j}\right|
        \le\sum_{j=0}^{t-1}|r_-|^j
        \le\frac1{1-\sqrt c}=\frac{1+\sqrt c}{h}\le\frac2h.
        \]
        The finite-sum identity also covers repeated roots; $F_0=0$ is immediate.
		To bound $Z_t$, use the formula for $R_t$ with $c$ replaced by $b_\lambda$; for complex roots $|r-b_\lambda|=r(1-r)\le1-r$, and for real roots the same preceding inequalities apply.
		The recurrence also gives the exact identity
		\[
		g\sum_{j=1}^K F_j=1-Z_K,
		\qquad \left|g\sum_{j=L}^U F_j\right|\le6
		\quad(0\le L\le U).
		\]
		Since $R_t=F_{t+1}-cF_t$, the averaged response is
		\[
		\bar W_n(\lambda)=\frac{1-\delta\lambda}{n}
		\left(F_{2n-1}-F_{n-1}+h\sum_{j=n-1}^{2n-2}F_j\right).
		\]
		For $z=n\gamma\lambda\ge1$, \eqref{eq:app-root-bounds}, $g\ge h\gamma\lambda/2$, and $nh\ge1$ give
		$|\bar W_n|^2\le64/z+288/z^2\le352/z$.
		For $z<1$, use $|\bar W_n|\le3$.
		Thus
		\begin{equation}\label{eq:app-mean-filter}
			\bar W_n(\lambda)^2\le\frac{1024}{1+n\gamma\lambda}.
		\end{equation}
		
		\par\smallskip\noindent\textbf{Step 2: impulse-response energy and stochastic feedback.}\enspace
		Use \eqref{eq:app-noise} with $\mathbf{z}_t=\mathbf{u}_t$.
		The query impulse response to an innovation has
		$\phi_0=q$, $\phi_1=a_\lambda q-c\delta$, and the same scalar recurrence.
		Let $\mathcal N_\lambda(z)=\sum_{j\ge0}\phi_jz^{-(j+1)}$ denote the corresponding deterministic transfer function.
		Its impulse-response energy is the squared $\mathcal H_2$ norm \citep{dullerud2000}, given by
		\begin{equation}\label{eq:app-impulse-energy}
			V_\lambda:=\norm{\mathcal N_\lambda}_{\mathcal H_2}^2=\sum_{j\ge0}\phi_j^2
			=\frac{(1+c)(q-c\delta)+c\delta(q+c\delta)\lambda}
			{\lambda(h+c\delta\lambda)[2(1+c)-(q+c\delta)\lambda]}.
		\end{equation}
		To verify the identity, set $C_\lambda=\sum_{j\ge0}\phi_j\phi_{j+1}$ and sum the recurrence to obtain
		\begin{align*}
			(1+b_\lambda)C_\lambda&=a_\lambda V_\lambda-c\delta q,\\
			V_\lambda&=(a_\lambda^2+b_\lambda^2)V_\lambda
			-2a_\lambda b_\lambda C_\lambda+q^2+c^2\delta^2-2a_\lambda c\delta q.
		\end{align*}
		Eliminating $C_\lambda$ gives \eqref{eq:app-impulse-energy}; summability follows from the strict root bounds.
		In the parameter range above, this implies
		\[
		\lambda^2V_\lambda
		\le\frac{D_q\lambda}{h+c\delta\lambda}+2\delta\lambda.
		\]
		In particular, $D_q=h(\delta+\eta)$ and $c\ge1/2$ imply
		\[
		\lambda^2V_\lambda
		\le 3\delta\lambda+\frac{h\eta\lambda}{h+c\delta\lambda}.
		\]
		For any set of spectral indices $\mathcal I$, summing this inequality over the head and tail gives
		\begin{equation}\label{eq:app-feedback-split}
			J=\sum_i\lambda_i^2V_{\lambda_i}
			\le 3\delta\tr \mathbf{H}+\frac{2h\eta}{\delta}|\mathcal I|
			+\eta\sum_{i\notin\mathcal I}\lambda_i.
		\end{equation}
		This head--tail estimate controls the additional noise amplification generated by momentum.
        For the chosen parameters, $h\eta=q-\delta\le\beta\gamma=\delta/(\psi\ell)$ and $\eta\le\gamma/2$.
        Substituting these inequalities and \eqref{eq:app-split} directly into \eqref{eq:app-feedback-split} gives
        \[
        J\le\frac{3}{2\psi}+\frac{2}{\psi}+\frac{1}{4\psi}
          =\frac{15}{4\psi}\le\frac8\psi,
        \qquad \kappa J\le\frac1{32}.
        \]
		Let $r_t=\E\norm{\mathbf{u}_t-\mathbf{w}_*}_{\mathbf{H}}^2$.
		Expanding the actual recursion with deterministic spectral impulse matrices and using martingale orthogonality yields
		\[
		r_t\le9B_0+\sum_{s<t}K_{t-1-s}(\kappa r_s+\sigma^2),
		\qquad K_j=\sum_i\lambda_i^2\phi_j(\lambda_i)^2,\qquad
		\sum_{j\ge0}K_j=J.
		\]
		Finite-time induction, justified by \eqref{eq:app-noise}, gives
		\[
		r_t\le\frac{9B_0+J\sigma^2}{1-\kappa J}
		\le18B_0+\frac{16\sigma^2}{\psi}.
		\]
		Hence $\E[\bm{\xi}_t\bm{\xi}_t^\top]\preceq V\mathbf{H}$ with $V=18\kappa B_0+2\sigma^2$.
		
		\par\smallskip\noindent\textbf{Step 3: variance of the tail average.}\enspace
		The impulse response for $\mathbf{w}_t$ is
		$b_j(\lambda)=\delta R_j(\lambda)+(q-\delta)F_j(\lambda)$.
		By \eqref{eq:app-root-bounds} and $2(q-\delta)/h=\gamma-\delta$,
		$|b_j|\le6\gamma$.
		Moreover, the response to a constant forcing satisfies
		\[
		\sum_{j=0}^{t-1}b_j(\lambda)=\frac{1-W_t(\lambda)}\lambda.
		\]
		The coefficient $d_s(\lambda)$ of $\bm{\xi}_s$ in $\bar{\mathbf{w}}_n$ is $1/n$ times a sum of at most $n$ consecutive $b_j$'s.
		The two bounds just obtained imply
		\[
		|d_s(\lambda)|\le\min\{6\gamma,12/(n\lambda)\},\qquad
		\sum_s d_s(\lambda)^2
		\le\frac{288}{n\lambda^2}\min\{1,(n\gamma\lambda)^2\},
		\]
		where the sum includes all innovations before and during the averaging window and contains fewer than $2n$ terms.
		Combining this bound with $\E[\bm{\xi}_s\bm{\xi}_s^\top]\preceq V\mathbf{H}$, martingale orthogonality, and \eqref{eq:app-mean-filter} proves \eqref{eq:app-momentum-spectral}.
	\end{proof}
	
	\subsection{Momentum parameters and the power-law rate}\label{app:momentum-rate}
	\begin{proof}[Proof of \eqref{eq:prelim-asgd}]
		\par\smallskip\noindent\textbf{Step 1: balance the head, tail, and time constraints.}\enspace
		For $b\ge a$, use \eqref{eq:app-sgd-parameters} with zero momentum; the SGD result proves \eqref{eq:prelim-asgd} in this regime.
		It remains to consider $1<b<a$.
		Fix $C_0\ge\max\{1,H_0\}$ sufficiently large that
		$(2C_0)^a\ge c_+2^{a-1}/(a-1)$, and fix $\psi\ge256\kappa$.
		Choose
		\begin{align}
			\ell_{\mathrm{stat}}&=\left[2\psi(2C_0)^a n^{a/b-1}\right]^{1/(a-1)},
			&\ell_{\mathrm{cap}}&=\left[\frac{n(2C_0)^{a-1}}\psi\right]^{1/a},\notag\\
			\ell&=\min\{\ell_{\mathrm{stat}},\ell_{\mathrm{cap}}\},
			&\delta&=\frac1{4\psi C_0},\qquad
			\gamma=\frac{\ell^{a-1}}{2\psi(2C_0)^a},\label{eq:app-asgd-parameters}
		\end{align}
		and define $\beta,c,q$ by \eqref{eq:app-filter-parameters}.
		These choices depend only on $n$ and the class parameters.
		For sufficiently large $n$, both cutoffs exceed $2C_0$, so $\gamma/\delta=(\ell/(2C_0))^{a-1}>1$ and $0<\beta\le1/\psi$.
		Also
		\[
		n(1-c)=\frac{2n\beta}{1+\beta}
		\ge n\beta=\frac{n(2C_0)^{a-1}}{\psi\ell^a}\ge1.
		\]
		Take $\mathcal I=\{i\le d:i\le\lfloor\ell\rfloor\}$.
		Then $|\mathcal I|\le\ell$, $\delta\tr \mathbf{H}\le1/(4\psi)$, and, since $\ell\ge2$,
		\[
		\sum_{i\notin\mathcal I}\lambda_i
		\le\frac{c_+}{a-1}\lfloor\ell\rfloor^{1-a}
		\le\frac{c_+2^{a-1}}{a-1}\ell^{1-a}.
		\]
		The choice of $C_0$ gives $\gamma\sum_{i\notin\mathcal I}\lambda_i\le1/(2\psi)$.
		All conditions of Lemma~\ref{lem:momentum-filter} are therefore satisfied.
		
		\par\smallskip\noindent\textbf{Step 2: convert the spectral bound into a risk rate.}\enspace
		Define $k=(n\gamma)^{1/a}$.
		Substituting \eqref{eq:app-asgd-parameters}~shows
		\[
		k=\min\{n^{1/b},c_*n^{(2a-1)/a^2}\},\qquad
		c_*=2^{-1/a}(2C_0\psi)^{-(2a-1)/a^2}.
		\]
		By \eqref{eq:app-resolventsum}, \eqref{eq:app-variancesum}, and Lemma~\ref{lem:momentum-filter},
		\[
		\E\mathcal E(\bar{\mathbf{w}}_n)
		\le C_{\mathrm u}\left\{k^{1-b}+\frac{k}{n}\right\}\le C_{\mathrm u}\, k^{1-b},
		\]
		where the last inequality follows from $k\le n^{1/b}$.
		This yields \eqref{eq:prelim-asgd}, since $n\asymp N$.
		The two iterates and their running tail sum use three $d$-dimensional vectors; SGD needs only its iterate and the running sum.
		Together with Appendix~\ref{app:sgd}, this proves Theorem~\ref{thm:prelim-upper}.
	\end{proof}

	\section{Proof of Theorem~\ref{thm:main-upper}}\label{app:preconditioning}
	The proof separates spectral shaping, stochastic feedback, and the resulting bias--variance bound.
	First, cumulative shrinkage and a small-ball argument establish the spectral envelope in Lemma~\ref{lem:preconditioner} with exponentially high probability.
	Second, we apply the raw-gradient spectral bound of Lemma~\ref{lem:momentum-filter} in the preconditioned coordinates.
	Third, balancing head--tail feedback and the momentum accumulation time gives the effective cutoff in \eqref{eq:pc-cutoff}.
	Finally, we average the bias resolvent over the pilot using a quadratic variational formula, sum the variance in the original prediction norm, and control the exceptional event.
	Implementation and query details are collected at the end.
	All constants in this appendix depend only on the distribution-class parameters.
	We use $B_0,H_0,\kappa$ from Appendix~\ref{app:prelim-proofs}.
	It suffices to analyze the pilot branch of Algorithm~\ref{alg:preconditioned}, where
	$1<b<a^2/(2a-1)<a$ and $m\ge2$; the other cases follow from Theorem~\ref{thm:prelim-upper}.
	Choose a sufficiently large class-dependent constant $K\ge4$ and set
\begin{equation}\label{eq:pc-sample-allocation}
 n=\left\lfloor\frac{N}{K\log(e+\min\{m,N\})}\right\rfloor,
 \qquad M=N-2n,\qquad
 r=\left\lfloor\min\{m/2,n^\rho\}\right\rfloor.
\end{equation}
This specifies the sample allocation required by Algorithm~\ref{alg:preconditioned}; the choice of $K$ is completed in Lemma~\ref{lem:pc-exceptional}.
	Since $0<\rho<1/b<1$, for sufficiently large $N$ we have $2r\le d$, $M\ge c_{\mathrm l}\, r$, and $M+2n=N$.
	
	\subsection{The covariance sketch and its accuracy}\label{app:pilot}
	\paragraph{The deterministic sketch guarantee.}
	We use a batched implementation of Frequent Directions \citep{ghashami2016}.
	Maintain a $4r\times d$ buffer, initially zero, and insert incoming covariates into its zero rows.
	When the buffer is full, compute its singular values $s_1\ge\cdots\ge s_{4r}\ge0$ (padding with zeros if necessary) and right singular vectors.
	Initialize $\Delta=0$. At each compression, set $\tau=s_{2r}^2$, update $\Delta\gets\Delta+\tau$, and replace the squared singular values by $(s_j^2-\tau)_+$.
	The compressed matrix has fewer than $2r$ nonzero rows, leaving at least $2r$ slots for the next observations.
	After the last observation, apply the same compression once to the partially filled buffer, including its threshold in $\Delta$, and return $\Delta$ together with the at most $2r$ nonzero rows $\mathbf Q$.
	All matrices are stored as row sketches; no dense covariance matrix is formed.
	
	Let $\mathbf{X}$ contain the $M$ pilot covariates, $\mathbf{S}_M=\mathbf{X}^\top \mathbf{X}/M$, and $\widetilde{\mathbf{H}}=\mathbf{Q}^\top \mathbf{Q}/M$.
	At a compression with threshold $\tau$, the lost covariance has eigenvalues $\min\{s_j^2,\tau\}$, hence lies between zero and $\tau \mathbf{I}$.
	Its trace is at least $2r\tau$, since the first $2r$ squared singular values are at least $\tau$.
	Summing these losses over all compressions, and writing $\Delta$ for the sum of their thresholds, gives
	\[
	0\preceq \mathbf{X}^\top \mathbf{X}-\mathbf{Q}^\top \mathbf{Q}\preceq\Delta \mathbf{I},
	\qquad \norm{\mathbf{X}}_{\mathrm F}^2-\norm{\mathbf{Q}}_{\mathrm F}^2\ge2r\Delta.
	\]
	For any rank-$r$ orthogonal projector $\bm{\Pi}$, the lost energy in its range is at most $r\Delta$.
	Subtracting this from the trace lower bound yields
	$r\Delta\le\tr[(\mathbf{I}-\bm{\Pi})\mathbf{X}^\top \mathbf{X}]$ and hence
	\begin{equation}\label{eq:pc-fd}
		0\preceq \mathbf{S}_M-\widetilde{\mathbf{H}}
		\preceq \frac{\tr[(\mathbf{I}-\bm{\Pi})\mathbf{S}_M]}r \mathbf{I}.
	\end{equation}
	The buffer, its compression, and the final low-rank factorization require $\mathcal{O}(dr)$ working space, since $r\le d$.
	
	\paragraph{Compensating for the lost covariance.}
Let $\lambda_0:=\max\{1,c_+/(a-1)\}$, so that Algorithm~\ref{alg:preconditioner} uses $\lambda=\lambda_0r^{-a}$.
	Write $\widehat\lambda=\lambda+\Delta/M$ and
	$\mathbf R=\widetilde{\mathbf H}+\widehat\lambda\mathbf I$, so that $\mathbf P=r^{-1}\mathbf R^{-1}$.
	The deterministic sketch guarantee implies, for every pilot,
	\begin{equation}\label{eq:pc-ridge-domination}
		\mathbf R\succeq\mathbf S_M+\lambda\mathbf I,
		\qquad \mathbf R\succeq\lambda\mathbf I.
	\end{equation}
	Taking $\bm\Pi$ to be the population top-$r$ projector only in the analysis gives
	\[
	\E\frac{\Delta}{M}
	\le\frac1r\sum_{i>r}\lambda_i
	\le\frac{c_+}{a-1}r^{-a}\le\lambda.
	\]
	Since $\widetilde{\mathbf H}\preceq\mathbf S_M$ and $\E\mathbf S_M=\mathbf H$, it follows that
	\begin{equation}\label{eq:pc-mean-ridge}
		\E\mathbf R\preceq\mathbf H+2\lambda\mathbf I.
	\end{equation}
	Only this expectation bound, rather than upper-tail concentration, will be needed for the bias.
	The scalar correction is related to robust Frequent Directions \citep{luo2019rfd}; we add the full cumulative shrinkage, instead of half, to obtain the domination in \eqref{eq:pc-ridge-domination}.
	
	\paragraph{A lower-tail bound under fourth moments.}
	Lower-tail covariance control under bounded fourth moments is classical \citep{oliveira2013}.
	We give a regularized small-ball argument to make its dependence on the effective dimension explicit.
	\begin{lemma}[Regularized covariance lower bound]\label{lem:pc-concentration}
		There exist constants $c_0,a_0,C_{\mathrm{pil}}>0$, depending only on the class parameters, such that, for $\lambda=\lambda_0r^{-a}$ and $M\ge C_{\mathrm{pil}}r$,
		\[
		\Pr\{\mathbf S_M+\lambda\mathbf I
		\succeq c_0(\mathbf H+\lambda\mathbf I)\}
		\ge1-\exp(-a_0M).
		\]
	\end{lemma}
	\begin{proof}
		Put $\mathbf z=(\mathbf H+\lambda\mathbf I)^{-1/2}\mathbf x$ and
		$\mathbf A_\lambda=\E[\mathbf z\mathbf z^\top]$.
		Then $\mathbf0\preceq\mathbf A_\lambda\preceq\mathbf I$ and
		\[
		d_\lambda:=\tr\mathbf A_\lambda
		=\sum_i\frac{\lambda_i}{\lambda_i+\lambda}\le C_{\mathrm u}\, r.
		\]
		The directional fourth-moment condition is preserved by this linear transformation.
		For every unit vector $\mathbf v$ with $\mathbf v^\top\mathbf A_\lambda\mathbf v\ge1/2$, the Paley--Zygmund inequality gives
		\[
		\Pr\{|\mathbf v^\top\mathbf z|\ge1/2\}
		\ge\Pr\{(\mathbf v^\top\mathbf z)^2\ge\tfrac12\mathbf v^\top\mathbf A_\lambda\mathbf v\}
		\ge p_0,\qquad p_0=(4\kappa)^{-1}.
		\]
		Define $\chi(s)=\min\{1,(4|s|-1)_+\}$.
		This function takes values in $[0,1]$, is $4$-Lipschitz, vanishes at zero, and satisfies
		$s^2\ge\chi(s)/16$.
		For independent copies $\mathbf z_t$, let
		\[
		Z_M=\sup_{\norm{\mathbf v}_2\le1}
		\left|\frac1M\sum_{t<M}\chi(\mathbf v^\top\mathbf z_t)
		-\E\chi(\mathbf v^\top\mathbf z)\right|.
		\]
		Symmetrization and the Rademacher contraction inequality imply
		\[
		\E Z_M\le\frac{16}{M}\E\left\|\sum_{t<M}\epsilon_t\mathbf z_t\right\|_2
		\le16\sqrt{d_\lambda/M},
		\]
		where the $\epsilon_t$ are independent uniform signs, independent of the observations.
		Changing one observation changes $Z_M$ by at most $1/M$, so the bounded-differences inequality gives
		$\Pr\{Z_M>\E Z_M+u\}\le\exp(-2Mu^2)$.
		For a sufficiently large $C_{\mathrm{pil}}$, $M\ge C_{\mathrm{pil}}r$ ensures $\E Z_M\le p_0/4$.
		Taking $u=p_0/4$ shows that $Z_M\le p_0/2$ except with probability $\exp(-Mp_0^2/8)$.
		
		On this event, every unit vector with $\mathbf v^\top\mathbf A_\lambda\mathbf v\ge1/2$ satisfies
		\[
		\frac1M\sum_{t<M}(\mathbf v^\top\mathbf z_t)^2
		\ge\frac1{16M}\sum_{t<M}\chi(\mathbf v^\top\mathbf z_t)
		\ge\frac{p_0}{32}.
		\]
		For the remaining unit vectors, $\mathbf v^\top(\mathbf I-\mathbf A_\lambda)\mathbf v>1/2$.
		Consequently,
		\[
		\begin{aligned}
			&(\mathbf H+\lambda\mathbf I)^{-1/2}
			(\mathbf S_M+\lambda\mathbf I)
			(\mathbf H+\lambda\mathbf I)^{-1/2}\\
			&\hspace{2em}=\frac1M\sum_{t<M}\mathbf z_t\mathbf z_t^\top
			+\mathbf I-\mathbf A_\lambda
			\succeq\frac{p_0}{32}\mathbf I.
		\end{aligned}
		\]
		This proves the lemma with $c_0=p_0/32$ and $a_0=p_0^2/8$.
	\end{proof}
	
	Define the pilot event
	$\mathcal G=\{\mathbf R\succeq c_0(\mathbf H+\lambda\mathbf I)\}$.
	It is measurable with respect to $\mathbf P$, since $\mathbf R=r^{-1}\mathbf P^{-1}$.
	Lemma~\ref{lem:pc-concentration} and \eqref{eq:pc-ridge-domination} imply
	\begin{equation}\label{eq:pc-good}
		\Pr(\mathcal G^c)\le\exp(-a_0M),\qquad
		\mathbf R\succeq c_0(\mathbf H+\lambda\mathbf I)
		\quad\text{on }\mathcal G.
	\end{equation}
	Inverting gives the one-sided comparison
	\begin{equation}\label{eq:pc-comparison}
		\mathbf P\preceq\frac1{c_0r}(\mathbf H+\lambda\mathbf I)^{-1}
		\quad\text{on }\mathcal G.
	\end{equation}
	The matrices $\mathbf G=\mathbf P^{1/2}\mathbf H\mathbf P^{1/2}$ and
	$\mathbf H^{1/2}\mathbf P\mathbf H^{1/2}$ have the same eigenvalues.
	Eigenvalue monotonicity therefore gives constants $C_{\mathrm G},C_2$ such that
	\begin{equation}\label{eq:pc-spectrum}
		\tr\mathbf G\le C_{\mathrm G},\qquad
		\mu_i(\mathbf G)\le\frac{C_2}{r}\min\{1,(r/i)^a\}
		\quad\text{on }\mathcal G.
	\end{equation}
	All constants are uniform over the pilot realizations in $\mathcal G$.
	Together with $\mathbf R\succeq\lambda\mathbf I$ and \eqref{eq:pc-mean-ridge}, this proves Lemma~\ref{lem:preconditioner}.
	
	\subsection{Conditional moments under preconditioning}\label{app:pc-raw-moments}
	Condition on the pilot, and put $\mathbf z=\mathbf P^{1/2}\mathbf x$, $\bm\vartheta=\mathbf P^{-1/2}\mathbf w_*$, and $\mathbf G=\E[\mathbf z\mathbf z^\top\mid\mathbf P]$.
	The raw-gradient updates are exactly Algorithm~\ref{alg:asgd} in the coordinates $\mathbf P^{-1/2}\mathbf w$.
	Assumptions~\ref{ass:covariates}--\ref{ass:noise} are preserved by this linear change of coordinates:
	\begin{equation}\label{eq:pc-raw-moments}
	\begin{gathered}
	\E[\mathbf z\mathbf z^\top\mathbf C\mathbf z\mathbf z^\top\mid\mathbf P]
	\preceq\kappa\tr(\mathbf G\mathbf C)\mathbf G\quad(\mathbf C\succeq0),\\
	\E[\varepsilon^2\mathbf z\mathbf z^\top\mid\mathbf P]\preceq\sigma^2\mathbf G,
	\qquad \norm{\bm\vartheta}_{\mathbf G}^2=\norm{\mathbf w_*}_{\mathbf H}^2\le B_0.
	\end{gathered}
	\end{equation}
	Conditional centering follows from $\E[\varepsilon\mid\mathbf x]=0$.
	Thus Lemma~\ref{lem:momentum-filter} applies directly with covariance $\mathbf G$, without a source condition in its eigenbasis.

	\subsection{Parameter choices and feedback control}\label{app:pc-parameters}
	Choose $C_0\ge\max\{1,C_{\mathrm G},H_0\}$ and $C_{\mathrm{tail}}>0$ such that \eqref{eq:pc-spectrum} implies
	\[
	\sum_{i>\lfloor\ell\rfloor}\mu_i(\mathbf G)
	\le C_{\mathrm{tail}}r^{a-1}\ell^{1-a}\qquad(\ell\ge2r).
	\]
	Fix $\psi\ge256\kappa$, $\delta=(4\psi C_0)^{-1}$, and
	\[
	0<\epsilon\le\min\{1,(2\psi C_{\mathrm{tail}})^{-1},\delta/(4\psi)\}.
	\]
	The remaining parameters are
	\begin{equation}\label{eq:pc-parameters}
	\begin{aligned}
	\ell&=(nr^{a-1})^{1/a},&
	\gamma&=\epsilon(\ell/r)^{a-1},\\
	\beta&=\frac{\delta}{\psi\ell\gamma},&
	 c&=\frac{1-\beta}{1+\beta},\qquad
	 q=\frac{\delta+\beta\gamma}{1+\beta}.
	\end{aligned}
	\end{equation}
	Since $r\le n^\rho$ and $\rho<1/b<1$, $\ell/r=(n/r)^{1/a}\to\infty$ uniformly in $m$.
	For sufficiently large $N$, $\gamma>\delta$, $c\ge1/2$, and
	\[
	n\beta=\frac{\delta}{\psi\epsilon}\ge4,\qquad
	n(1-c)\ge n\beta\ge1,\qquad
	0<q-\delta\le\frac{\delta}{\psi\ell}<c\delta.
	\]
	In particular, the chosen recursion belongs to the class in Definition~\ref{def:two-state-class}, with $\theta=1$ and $\omega=(q-\delta)/(c\delta)\in(0,1)$.
	On $\mathcal G$, take $\mathcal I=\{1,\ldots,\lfloor\ell\rfloor\}\cap\{1,\ldots,d\}$.
	The conditions of Lemma~\ref{lem:momentum-filter} follow from
	\[
	\delta\tr\mathbf G\le\frac1{4\psi},\qquad
	\gamma\sum_{i\notin\mathcal I}\mu_i(\mathbf G)
	\le\epsilon C_{\mathrm{tail}}\le\frac1{2\psi}.
	\]
	The lemma therefore closes the multiplicative-noise feedback with constants uniform over good~pilots.
	The effective cutoff is
	\begin{equation}\label{eq:pc-cutoff}
	k=(n\gamma r^{a-1})^{1/a}
	=\epsilon^{1/a}n^\nu r^{1-\nu}\le n^{1/b}.
	\end{equation}
	Moreover, $k/r\to\infty$ uniformly over the chosen ranks.
	With $h=1-c$ and $\eta=(q-\delta)/h=(\gamma-\delta)/2$, the exact parameters give
	\[
	\gamma\asymp\eta\asymp(n/r)^{(a-1)/a},\qquad
	h\asymp n^{-1},\qquad q-\delta\asymp(nr^{a-1})^{-1/a}.
	\]
	These orders exhibit how the stored rank controls the admissible momentum gain and effective spectral cutoff.

	\subsection{Risk averaged over the good pilot event}\label{app:pc-good-risk}
	The spectral envelope controls the variance for each good pilot.
	To control the bias, we average its resolvent over the pilot rather than requiring an upper-tail covariance bound.
	\begin{lemma}[Prediction risk on the good event]\label{lem:pc-risk}
		For the parameters in \eqref{eq:pc-parameters},
		\[
		\E[\mathbf1_{\mathcal G}\mathcal E(\bar{\mathbf w}_n)]
		\le C_{\mathrm u}\left\{k^{1-b}+\frac{k}{n}\right\}\le C_{\mathrm u}\, k^{1-b},
		\]
		where $k$ is defined in \eqref{eq:pc-cutoff} and the expectation includes both pilot and training observations.
	\end{lemma}
	\begin{proof}
		\par\smallskip\noindent\textbf{Step 1: apply the spectral bound in preconditioned coordinates.}\enspace
		Fix a pilot in $\mathcal G$ and set $s_0=(n\gamma)^{-1}$.
		By \eqref{eq:pc-raw-moments}, Lemma~\ref{lem:momentum-filter} applies with $(\mathbf H,\mathbf w_*)$ replaced by $(\mathbf G,\bm\vartheta)$.
		Since $\norm{\mathbf P^{-1/2}(\bar{\mathbf w}_n-\mathbf w_*)}_{\mathbf G}^2=2\mathcal E(\bar{\mathbf w}_n)$, it gives
		\begin{equation}\label{eq:pc-original-risk}
		\begin{aligned}
		\E[\mathcal E(\bar{\mathbf w}_n)\mid\mathbf P]
		\le C\Big\{&s_0\bm\vartheta^\top\mathbf G(\mathbf G+s_0\mathbf I)^{-1}\bm\vartheta\\
		&+\frac1n\sum_i\min\{1,(n\gamma\mu_i(\mathbf G))^2\}\Big\}.
		\end{aligned}
		\end{equation}

		\par\smallskip\noindent\textbf{Step 2: average the bias resolvent over the pilot.}\enspace
        Set $t_0=n\gamma/r$. Completing the square gives a variational formula for the bias:
        \begin{equation}\label{eq:pc-bias-variational}
        \begin{aligned}
        s_0\bm\vartheta^\top\mathbf G(\mathbf G+s_0\mathbf I)^{-1}\bm\vartheta
        &=\min_{\mathbf z}\{\|\bm\vartheta-\mathbf z\|_{\mathbf G}^2+s_0\|\mathbf z\|^2\}\\
        &=\min_{\mathbf v}\{\|\mathbf w_*-\mathbf v\|_{\mathbf H}^2+t_0^{-1}\mathbf v^\top\mathbf R\mathbf v\}
        =:\mathcal B_{t_0}(\mathbf R),
        \end{aligned}
        \end{equation}
        where the second equality uses $\mathbf z=\mathbf P^{-1/2}\mathbf v$ and $\mathbf P^{-1}=r\mathbf R$.
        Let $\E_{\mathrm{pil}}$ denote expectation over the pilot observations.
        Positivity, $\E\min\le\min\E$, and \eqref{eq:pc-mean-ridge} yield
        \begin{equation}\label{eq:pc-bias-jensen}
        \E_{\mathrm{pil}}[\mathbf1_{\mathcal G}\mathcal B_{t_0}(\mathbf R)]
        \le\mathcal B_{t_0}(\E_{\mathrm{pil}}\mathbf R)
        \le\mathcal B_{t_0}(\mathbf H+2\lambda\mathbf I).
        \end{equation}
        The expectation of $\mathbf R$ is finite by \eqref{eq:pc-mean-ridge}; no upper-tail concentration or commutativity is needed.
        The final minimization separates in the eigenbasis of $\mathbf H$, giving
        \begin{equation}\label{eq:pc-bias}
        \begin{aligned}
        \mathcal B_{t_0}(\mathbf H+2\lambda\mathbf I)
        &=\sum_i\lambda_i(w_*^{(i)})^2
          \frac{\lambda_i+2\lambda}{(1+t_0)\lambda_i+2\lambda}\\
        &\le\frac{B_0}{1+t_0}
          +\sum_i\frac{\lambda_i(w_*^{(i)})^2}{1+t_0\lambda_i/(2\lambda)}
        \le C_{\mathrm u}\left\{\frac r{n\gamma}+k^{1-b}\right\}.
        \end{aligned}
        \end{equation}
        The last inequality is \eqref{eq:app-resolventsum} with $\tau=t_0/(2\lambda)=k^a/(2\lambda_0)$, which applies for sufficiently large $n$ since $1<b<a$.

		\par\smallskip\noindent\textbf{Step 3: sum the variance and combine the estimates.}\enspace
		On $\mathcal G$, \eqref{eq:pc-spectrum} gives
		$n\gamma\mu_i(\mathbf G)\le C(k/i)^a$.
		Splitting at $k\ge1$ yields
		\[
		\sum_i\min\{1,(n\gamma\mu_i(\mathbf G))^2\}\le C_{\mathrm u}\, k.
		\]
		Multiply \eqref{eq:pc-original-risk} by $\mathbf1_{\mathcal G}$ and average over the pilot.
		Combining the uniform variance bound with \eqref{eq:pc-bias} gives
		\[
		\E[\mathbf1_{\mathcal G}\mathcal E(\bar{\mathbf w}_n)]
		\le C_{\mathrm u}\left\{\frac r{n\gamma}+k^{1-b}+\frac{k}{n}\right\}.
		\]
		Finally, $k\le n^{1/b}$ implies $k/n\le k^{1-b}$, while
		$\gamma\ge\delta$, $r\le n^\rho$, and $\rho<1/b$ imply
		$r/(n\gamma)\le C_{\mathrm u}\, n^{-(b-1)/b}\le k^{1-b}$.
		Thus
		\begin{equation}\label{eq:pc-good-risk}
			\E[\mathbf1_{\mathcal G}\mathcal E(\bar{\mathbf w}_n)]\le Ck^{1-b}.
		\end{equation}
	\end{proof}
	
	\subsection{Risk on exceptional pilot realizations}\label{app:pc-bad-risk}
	We control the raw-gradient recursion for every pilot using only the stated moment assumptions.
	\begin{lemma}[Exceptional-event contribution]\label{lem:pc-exceptional}
		For a sufficiently large class-dependent $K$ in \eqref{eq:pc-sample-allocation},
		\begin{equation}\label{eq:pc-bad-risk}
		\E[\mathbf1_{\mathcal G^c}\mathcal E(\bar{\mathbf w}_n)]\le C\mathrm e^{-cN}.
		\end{equation}
	\end{lemma}
	\begin{proof}
		Assumptions~\ref{ass:covariates}--\ref{ass:noise} imply
		\[
		\E\norm{\mathbf x y}^2\le(\kappa B_0+\sigma^2)\tr\mathbf H\le C_{\mathrm u}\,1,
		\qquad
		\E\norm{\mathbf x\mathbf x^\top\mathbf z}^2
		\le\kappa\tr(\mathbf H)\norm{\mathbf z}_{\mathbf H}^2
		\le C_{\mathrm u}\,\norm{\mathbf z}^2
		\]
		for every deterministic $\mathbf z$; the same estimate holds conditionally for queries independent of the fresh sample.
		For a fixed pilot, put $\mathbf v_t=\mathbf u_t-\mathbf w_t$ and
		$a_t=(\E[\norm{\mathbf w_t}^2+\norm{\mathbf v_t}^2\mid\mathbf P])^{1/2}$.
		The exact recursion is
		\[
		\begin{aligned}
		\mathbf w_{t+1}&=\mathbf w_t+\mathbf v_t-\delta\mathbf P\mathbf x_{M+t}\mathbf x_{M+t}^\top(\mathbf w_t+\mathbf v_t)+\delta\mathbf P\mathbf x_{M+t}y_{M+t},\\
		\mathbf v_{t+1}&=c\mathbf v_t-(q-\delta)\mathbf P\mathbf x_{M+t}\mathbf x_{M+t}^\top(\mathbf w_t+\mathbf v_t)+(q-\delta)\mathbf P\mathbf x_{M+t}y_{M+t}.
		\end{aligned}
		\]
		The parameters $c,\delta,q-\delta$ are uniformly bounded.
		Minkowski's inequality therefore yields
		\[
		a_{t+1}\le C(1+\norm{\mathbf P}_{\mathrm{op}})a_t+C\norm{\mathbf P}_{\mathrm{op}}.
		\]
		From zero initialization and $\norm{\mathbf P}_{\mathrm{op}}\le C_{\mathrm u}\, r^{a-1}$, finite expansion gives
		\begin{equation}\label{eq:pc-raw-growth}
		\E[\mathcal E(\bar{\mathbf w}_n)\mid\mathbf P]
		\le C\exp\{C_1N_{\mathrm{tr}}\log(e+r)\},\qquad N_{\mathrm{tr}}=2n.
		\end{equation}
		Here the target contribution uses only $\norm{\mathbf w_*}_{\mathbf H}^2\le B_0$.
		Since $\log(e+r)\le\log(e+\min\{m,N\})$, $N_{\mathrm{tr}}=2n\le2N/[K\log(e+\min\{m,N\})]$, and $M=N-N_{\mathrm{tr}}\ge N/2$ for $K\ge4$, \eqref{eq:pc-good} gives
		\[
		\E[\mathbf1_{\mathcal G^c}\mathcal E(\bar{\mathbf w}_n)]
		\le C\exp\{-a_0M+C_1N_{\mathrm{tr}}\log(e+r)\}
		\le C\mathrm e^{-a_0N/4}
		\]
		provided $K\ge8C_1/a_0$.
	\end{proof}

	\subsection{Completion of the main theorem}\label{app:pc-completion}
	\begin{proof}[Proof of Theorem~\ref{thm:main-upper}]
		Combining \eqref{eq:pc-cutoff}, \eqref{eq:pc-good-risk}, and \eqref{eq:pc-bad-risk}, and using
		$r\asymp\min\{m+1,n^\rho\}$ for $m\ge2$, gives
		\[
		\sup_{\D\in\mathcal P_d}\E_\D\mathcal E(\bar{\mathbf{w}}_n)
		\le C_{\mathrm u}\left\{n^{-(b-1)/b}
		+n^{-\nu(b-1)}(m+1)^{-(1-\nu)(b-1)}\right\}.
		\]
		Indeed, $\nu+\rho(1-\nu)=1/b$, so truncating the rank at $n^\rho$ only contributes another constant multiple of the statistical term.
		Substituting $n\asymp N/\log(e+\min\{m,N\})$ from \eqref{eq:pc-sample-allocation} gives \eqref{eq:main-upper} in the pilot branch.
		For $m<2$, the ASGD bound in Theorem~\ref{thm:prelim-upper} gives the same inequality up to a constant.
		For $\rho=0$, that theorem already attains the statistical rate, including its SGD specialization for $b\ge a$.
		
		Finally, $m+1\ge N^\rho$ implies $m+1\ge n^\rho$. Since $\nu+\rho(1-\nu)=1/b$ in the pilot branch, the risk is at most $C n^{-(b-1)/b}=C\{\log(e+\min\{m,N\})/N\}^{(b-1)/b}$, after adjusting $C$.
		Comparison with Theorem~\ref{thm:statistical-lower} proves statistical optimality up to logarithmic factors.
	\end{proof}
	
	\subsection{Low-rank representation}\label{app:pc-storage}
	Write $\widetilde{\mathbf{H}}=\mathbf{V}\operatorname{diag}(s_j)\mathbf{V}^\top$, using its at most $2r$ nonzero eigenvalues.
	Then
	\[
	\mathbf{P}=\frac1{r\widehat\lambda}\mathbf{I}+
	\frac1r\mathbf{V}\operatorname{diag}\bigl((s_j+\widehat\lambda)^{-1}-\widehat\lambda^{-1}\bigr)\mathbf{V}^\top,
	\qquad \widehat\lambda=\lambda+\Delta/M.
	\]
	Thus $\mathbf{P}=\alpha \mathbf{I}+\mathbf{D}$ with $\alpha>0$, $\mathbf{D}\preceq0$, and $\operatorname{rank}(\mathbf{D})\le2r\le m$.
	\subsection{Equivalence of the function-value and gradient formulation}\label{app:oracle-equivalence}
	For the query implementation described in Remark~\ref{rem:oracle-queries}, draw an independent $\mathbf{v}_j\sim\mathcal N(\mathbf{0},\mathbf{I}_d)$ for each pilot loss and feed
	$\mathbf{a}_j=\widehat{\nabla} f(\mathbf{v}_j)/\sqrt{2\widehat f(\mathbf{v}_j)}$ to Frequent Directions, setting $\mathbf{a}_j=\mathbf{0}$ when $\widehat f(\mathbf{v}_j)=0$.
	Fix a pilot observation $(\mathbf{x}_j,y_j)$ and condition on it.
	If $\mathbf{x}_j\ne\mathbf{0}$, the independent Gaussian probe $\mathbf{v}_j$ satisfies $\mathbf{x}_j^\top \mathbf{v}_j-y_j\ne0$ almost surely.
	Consequently, the vector supplied to Frequent Directions is
	\[
	\mathbf{a}_j=\frac{\mathbf{x}_j(\mathbf{x}_j^\top \mathbf{v}_j-y_j)}{|\mathbf{x}_j^\top \mathbf{v}_j-y_j|},
	\qquad \mathbf{a}_j\mathbf{a}_j^\top=\mathbf{x}_j\mathbf{x}_j^\top.
	\]
	If $\mathbf{x}_j=\mathbf{0}$, the specified vector is zero as well, whether or not the sample loss vanishes.
	The same covariance identity therefore holds almost surely for all pilot observations.
	The Frequent Directions guarantees in Appendix~\ref{app:pilot} apply to these signed rows, whose Gram matrix and projected energies equal those of the original covariates; the same scalar threshold is accumulated at each compression.
	
	For a training observation, the update requires only $\widehat\nabla f(\mathbf u_t)$ and multiplication by the stored representation of $\mathbf P$.
	Thus pilot construction uses one function value and one gradient query per observation, and training uses one gradient query per observation, for $\mathcal O(N)$ queries in total.
	The Gaussian probes require only one additional working vector.

	\section{Proof of the rank-dependent lower bound}\label{app:rank-lower}
Theorem~\ref{thm:main-upper} chooses the stepsize and momentum gain to control the noise accumulated along the preconditioned spectrum. How much progress does the same noise permit for a general method in $\mathcal C_m$? We answer this question through a single inequality that limits both gains over the entire training prefix, even when intermediate query errors are large.

\subsection{Algorithm class and mappings}\label{app:class-coverage}
\begin{definition}[Preconditioned momentum-based methods]\label{def:two-state-class}
Write $N_{\mathrm{tr}}\le N$ for the number of training observations, with any preprocessing samples included in the total budget $N$. An algorithm belongs to $\mathcal C_m$ if it uses $\mathbf P\succ0$, $\operatorname{rank}(\mathbf P-\alpha\mathbf I)\le m$ for some $\alpha>0$, fixed $c\in[0,1)$ and $\theta,\omega\in[0,1]$, and $\delta_0\ge\cdots\ge\delta_{N_{\mathrm{tr}}-1}\ge0$.
From $\mathbf w_0=\mathbf v_0=\mathbf0$, it updates, for $t=0,\ldots,N_{\mathrm{tr}}-1$,
\begin{equation}\label{eq:two-state-class}
\begin{aligned}
\mathbf u_t&=\mathbf w_t+\theta\mathbf v_t,\qquad
\mathbf g_t=\widehat\nabla f(\mathbf u_t),\\
\mathbf w_{t+1}&=\mathbf w_t+\mathbf v_t-\delta_t\mathbf P\mathbf g_t,\\
\mathbf v_{t+1}&=c\big[(1-\omega)\mathbf v_t+
\omega(\mathbf w_{t+1}-\mathbf w_t)\big],
\end{aligned}
\end{equation}
and returns $\widehat{\mathbf w}=\sum_{t=0}^{N_{\mathrm{tr}}}\pi_t\mathbf w_t$, where $\pi_t\ge0$ and $\sum_t\pi_t=1$.
All choices, including the training horizon and output weights, are made before training using only covariate information and randomness independent of the training samples.
\end{definition}

\begin{remark}[Representative momentum and preconditioned methods]\label{rem:class-coverage}
The class above includes a wide range of gradient-based as well
as momentum-based optimizers, including SGD with geometric or polynomial learning-rate decay \citep{ge2019step,wu2022}, heavy-ball updates \citep{pan2024heavyball,zhang2024}, and Nesterov momentum \citep{nesterov2004,lessard2016}.
It also contains the two-gain ASGD recursions of \citet{jain2018,li2024asgd} when $0\le q-\delta\le c\delta$, and QHM with convex mixing \citep{ma2019qhm}, after a change of state variables.
It further covers preconditioned methods like EigenPro spectral rescaling and empirical-covariance ridge inversion \citep{ma2017eigenpro,su2024preconditioning}.
The output allows last iterates, full and tail averages, and geometrically weighted averages \citep{neu2018averaging}.
Algorithm~\ref{alg:preconditioned} belongs to the class.
\end{remark}

For interpreting the class, the velocity update can be written directly as
\[
 \mathbf v_{t+1}=c\mathbf v_t-c\omega\delta_t\mathbf P\mathbf g_t.
\]
	For $c=0$, $\mathbf v_t=\mathbf0$ and the recursion is SGD.
	For $\omega=1$, induction gives $\mathbf v_t=c(\mathbf w_t-\mathbf w_{t-1})$ (with $\mathbf w_{-1}=\mathbf w_0$).
	Thus $\theta=0$ yields heavy-ball \citep{polyak1964}, while $\theta=1$ yields the fixed-parameter Nesterov update at $\mathbf w_t+c(\mathbf w_t-\mathbf w_{t-1})$ \citep{nesterov2004,lessard2016}.

	For constant steps $\delta_t=\delta$, a two-gain ASGD recursion in the form of Algorithm~\ref{alg:asgd} is obtained by setting $\mathbf v_t=\mathbf u_t-\mathbf w_t$.
	Then $\theta=1$ and $\omega=(q-\delta)/(c\delta)$ whenever $c>0$ and $0\le q-\delta\le c\delta$.
	In the notation $(\alpha_J,\beta_J,\gamma_J,\delta_J)$ of \citet{jain2018}, eliminating the auxiliary sequence gives
	\[
	c=\alpha_J(1-\beta_J),\qquad
	q=\alpha_J\delta_J+(1-\alpha_J)\gamma_J,\qquad \delta=\delta_J.
	\]
	This gives the stated inclusion on the parameter range $0\le q-\delta\le c\delta$.
	For the parameters of \citet{li2024asgd}, $\alpha_J=(1+\beta_J)^{-1}$ and $\beta_J=\delta_J/(\psi_J\ell_J\gamma_J)$, with $\gamma_J\ge\delta_J$ and $\psi_J\ell_J\ge1$.
	Hence
	\[
	c=\frac{1-\beta_J}{1+\beta_J},\qquad
	q-\delta=\frac{\beta_J(\gamma_J-\delta_J)}{1+\beta_J}\in[0,c\delta],
	\]
	where the last inequality is equivalent to $\beta_J\gamma_J\le\delta_J$.
	Our parameter choices satisfy these relations by Appendix~\ref{app:pc-parameters}.

	For QHM \citep{ma2019qhm}, write the updates as
	\[
	\mathbf b_{t+1}=\beta_Q\mathbf b_t+(1-\beta_Q)\mathbf g_t,\qquad
	\mathbf w_{t+1}=\mathbf w_t-\alpha_Q\mathbf P[(1-\nu_Q)\mathbf g_t+\nu_Q\mathbf b_{t+1}],
	\]
	with $\alpha_Q>0$, $\beta_Q\in[0,1)$, and $\nu_Q\in[0,1]$.
	Set $\mathbf v_t=-\alpha_Q\nu_Q\beta_Q\mathbf P\mathbf b_t$.
	The resulting class parameters are
	\[
	\theta=0,\quad c=\beta_Q,\quad
	\delta=\alpha_Q(1-\nu_Q\beta_Q),\quad
	\omega=\frac{\nu_Q(1-\beta_Q)}{1-\nu_Q\beta_Q}\in[0,1].
	\]

\subsection{Noise amplification in the upper and lower bounds}\label{app:rank-feedback}
Condition on the choices made before training. We work in prediction coordinates, in which the covariates $\mathbf x_t^{\mathrm{wh}}=\mathbf H^{-1/2}\mathbf x_t$ have identity covariance. Write
\[
 \mathbf e_{u,t}^{\mathrm{wh}}=\mathbf H^{1/2}(\mathbf u_t-\mathbf w_*),\qquad
 \mathbf e_{w,t}^{\mathrm{wh}}=\mathbf H^{1/2}(\mathbf w_t-\mathbf w_*),\qquad
 \mathbf v_t^{\mathrm{wh}}=\mathbf H^{1/2}\mathbf v_t,\qquad
 \boldsymbol\xi_t^{\mathrm{wh}}=\mathbf H^{-1/2}(\nabla f(\mathbf u_t)-\mathbf g_t).
\]
The preconditioned gradient in these coordinates is
$\mathbf H^{1/2}\mathbf P\mathbf g_t=\mathbf G^{\mathrm{wh}}(\mathbf e_{u,t}^{\mathrm{wh}}-\boldsymbol\xi_t^{\mathrm{wh}})$,
where $\mathbf G^{\mathrm{wh}}=\mathbf H^{1/2}\mathbf P\mathbf H^{1/2}$.
Its eigenvalues $\mu_1\ge\cdots\ge\mu_d$ are precisely those of $\mathbf G=\mathbf P^{1/2}\mathbf H\mathbf P^{1/2}$ in Lemma~\ref{lem:preconditioner}, since the two matrices are $\mathbf A\mathbf A^\top$ and $\mathbf A^\top\mathbf A$ for $\mathbf A=\mathbf H^{1/2}\mathbf P^{1/2}$. Their eigenvectors need not coincide with those of $\mathbf H$.

\paragraph{How query errors generate noise.}
Take $\lambda_i=c_0i^{-a}$ for $c_0\in[c_-,c_+]$, independent $\mathbf x\sim\mathcal N(\mathbf0,\mathbf H)$ and $\varepsilon\sim\mathcal N(0,\sigma^2)$, and a random target with
$(\mathbf H^{1/2}\mathbf w_*)^{(i)}=\sqrt A\,i^{-b/2}\epsilon_i$ in the eigenbasis of $\mathbf H$.
The signs $\epsilon_i$ are independent and uniform on $\{-1,1\}$, drawn once for the entire run. Each~instance belongs to $\mathcal P_d$ by the Gaussian fourth-moment formula and $K_4\ge3$.
Let $\E_t$ and $\Cov_t$ condition also on the signs and the history before observation $t$. Writing $\mathbf e=\mathbf e_{u,t}^{\mathrm{wh}}$, we have
$\boldsymbol\xi_t^{\mathrm{wh}}=(\mathbf I-\mathbf x_t^{\mathrm{wh}}(\mathbf x_t^{\mathrm{wh}})^\top)\mathbf e+\varepsilon_t\mathbf x_t^{\mathrm{wh}}$.
Thus $\E_t\boldsymbol\xi_t^{\mathrm{wh}}=\mathbf0$ and
\begin{equation}\label{eq:rank-noise}
 (\sigma^2+\norm{\mathbf e}^2)\mathbf I
 \preceq\Cov_t(\boldsymbol\xi_t^{\mathrm{wh}})
 =(\sigma^2+\norm{\mathbf e}^2)\mathbf I+\mathbf e\mathbf e^\top
 \preceq(\sigma^2+K_4\norm{\mathbf e}^2)\mathbf I.
\end{equation}
Lemma~\ref{lem:app-moments} gives the upper inequality throughout $\mathcal P_d$. The lower inequality forces every direction to receive noise proportional to the total query error. Averaging over the signs and training observations, put
\[
 Q_t=\E\norm{\mathbf e_{u,t}^{\mathrm{wh}}}^2,\qquad F_t=\sigma^2+Q_t,\qquad
 R=\E\norm{\mathbf H^{1/2}(\widehat{\mathbf w}-\mathbf w_*)}^2=2\E\mathcal E(\widehat{\mathbf w}).
\]

\paragraph{A common measure of noise amplification.}
Let $h=1-c$, $q_t=(1+\theta c\omega)\delta_t$ and $\eta_t=c\omega\delta_t/h$.
Here $q_t$ is the gradient coefficient in the next query, and $\eta_t$ is the extra displacement from the subsequent decay of the injected velocity.
For $s\ge0$ and $\mathcal I\subseteq[d]:=\{1,\ldots,d\}$, define
\begin{equation}\label{eq:rank-J}
 J_{t,s}(\mathcal I)=\sum_{i\in\mathcal I}
 \left(\delta_t\mu_i+\frac{h\eta_t\mu_i}{h+s+\delta_t\mu_i}\right).
\end{equation}
In the preconditioned branch of Algorithm~\ref{alg:preconditioned}, $q_t=q$, $\delta_t=\delta$ and $\eta_t=\eta=(q-\delta)/h$.
On the event in \eqref{eq:pc-good}, the parameters in \eqref{eq:pc-parameters} satisfy $c\ge1/2$, $\delta\le q\le2\delta$ and $\delta\mu_i\le1/2$.
Since $q-c\delta=h(\delta+\eta)$, the impulse-response identity \eqref{eq:app-impulse-energy} gives
\begin{equation}\label{eq:rank-J-upper}
 \mu^2V_\mu
 =\frac{(1+c)(q-c\delta)\mu+c\delta(q+c\delta)\mu^2}
 {(h+c\delta\mu)[2(1+c)-(q+c\delta)\mu]}
 \asymp\delta\mu+\frac{h\eta\mu}{h+\delta\mu}.
\end{equation}
Thus $J$ in \eqref{eq:app-feedback-split} is comparable to $J_{t,0}([d])$.
Splitting the fraction at $\ell$ gives the head and tail terms $h\eta\ell/\delta$ and $\eta\sum_{i>\ell}\mu_i$ in \eqref{eq:main-noise-feedback}, using Lemma~\ref{lem:preconditioner} for the tail.
Lemma~\ref{lem:momentum-filter} keeps $K_4J$ small to bound every query error. We now reverse this argument. A bound on a single $Q_t$ will limit both the stepsize and the momentum gain through \eqref{eq:rank-J}.

\subsection{From noise amplification to the rank lower bound}\label{app:rank-argument}
Put $p=\log(eN)$. The next three lemmas give the proof of Theorem~\ref{thm:rank-lower}. We state them together and defer their proofs to Appendices~\ref{app:rank-query}--\ref{app:rank-signal}.

\begin{lemma}[One query error limits noise amplification]\label{lem:rank-query}
If $0<t<N_{\mathrm{tr}}$, $Q_t\le\sigma^2N^2$ and $32p/t\le s\le1$, then for every $\mathcal I\subseteq[d]$ with $|\mathcal I|\le1/s$,
\begin{equation}\label{eq:rank-budget}
 J_{t,s}(\mathcal I)=\sum_{i\in\mathcal I}
 \left(\delta_t\mu_i+\frac{h\eta_t\mu_i}{h+s+\delta_t\mu_i}\right)\le10.
\end{equation}
No bound on earlier query errors is required.
\end{lemma}

To handle large query errors, consider omitting a deterministic set $\mathcal B$ of gradients in the noiseless recursion. We measure the potential benefit of restoring them by $\Delta(\mathcal B)$ and the cumulative gain of the retained updates by $\mathcal T(\mathcal B)$, where
\begin{equation}\label{eq:rank-gain-def}
 \Delta(\mathcal B)=\sum_{t\in\mathcal B}F_t^{-1},\qquad
 \mathcal T(\mathcal B)=\alpha\sum_{t\notin\mathcal B}
 \left(\delta_t+\frac{h\eta_t}{h+N^{-1}}\right).
\end{equation}
Both quantities refer to the original recursion over $0\le t<N_{\mathrm{tr}}$.

\begin{lemma}[The residual spectrum limits cumulative gain]\label{lem:rank-gain}
Let $1\le j\le N$ be an integer with $d\ge(Nj^{a-1})^{1/a}$. Suppose that for a fixed $c_*>0$,
\begin{equation}\label{eq:rank-spectrum}
 \mu_i\ge c_*\alpha i^{-a}\qquad
 \bigl(j\le i\le(Nj^{a-1})^{1/a},\ i\in\mathbb N\bigr).
\end{equation}
Then there exists a deterministic set $\mathcal B\subseteq\{0,\ldots,N_{\mathrm{tr}}-1\}$ such that
\begin{equation}\label{eq:rank-gain}
 \Delta(\mathcal B)\le Cjp,\qquad
 \mathcal T(\mathcal B)\le C N^{2-1/a}j^{(a-1)^2/a}p^{1/a},
\end{equation}
where $C$ depends only on the class parameters and $c_*$.
\end{lemma}

\begin{lemma}[Small cumulative gain leaves source energy unlearned]\label{lem:rank-signal}
There exist class constants $c_1,c_2>0$ such that for any deterministic $\mathcal B$ and integer $1\le K\le d$ with $m\le K/4$,
\begin{equation}\label{eq:rank-signal}
 \mathcal T(\mathcal B)\le c_1 K^a
 \quad\Longrightarrow\quad
 R\ge\frac{c_2 K^{1-b}}{1+AK^{-b}\Delta(\mathcal B)}.
\end{equation}
If $\mathcal B$ contains every update, the implication holds for all $m$.
\end{lemma}

\begin{proof}[Proof of Theorem~\ref{thm:rank-lower}]
First omit every gradient. With $K=\lfloor N^{1/b}\rfloor$, we have $\mathcal T(\mathcal B)=0$ and $\Delta(\mathcal B)\le N/\sigma^2$. Lemma~\ref{lem:rank-signal} gives $R\gtrsim N^{-(b-1)/b}$ for every $m$. Define
\begin{equation}\label{eq:rank-cutoff}
 r_m=m+1,\qquad k=N^\nu r_m^{1-\nu}p^{1/a^2}.
\end{equation}
The statistical bound suffices when $k\ge N^{1/b}$. Otherwise $r_m<N^\rho<N$ and $r_m\le(Nr_m^{a-1})^{1/a}\le k$.
Since $\operatorname{rank}(\mathbf G^{\mathrm{wh}}-\alpha\mathbf H)\le m$, rank interlacing gives
\begin{equation}\label{eq:rank-interlacing}
 \mu_i\ge\alpha\lambda_{i+m}\quad(i+m\le d),\qquad
 \mu_i\le\alpha\lambda_{i-m}\quad(i>m).
\end{equation}
For $j=r_m$, the indices in \eqref{eq:rank-spectrum} satisfy $i+m\le2i\le2k\le d$ if $D_*\ge2$.
Hence \eqref{eq:rank-spectrum} holds with $c_*=2^{-a}c_-$, and Lemma~\ref{lem:rank-gain} gives
\[
 \Delta(\mathcal B)\lesssim r_m p,\qquad
 \mathcal T(\mathcal B)\lesssim N^{2-1/a}r_m^{(a-1)^2/a}p^{1/a}=k^a.
\]
Take $K=\lceil Ck\rceil$ for a fixed $C\ge4$ large enough that $\mathcal T(\mathcal B)\le c_1K^a$, and choose $D_*$ large enough that $K\le d$.
Now $K^{-b}\Delta(\mathcal B)\lesssim k^{1-b}p=o(1)$, so Lemma~\ref{lem:rank-signal} yields $R\gtrsim k^{1-b}$.
Averaging over the pretraining choices, bounding the prior mean by the worst-case risk, and taking the infimum over $\mathcal C_m$ proves \eqref{eq:rank-lower}.
\end{proof}

\subsection{Proof of Lemma~\ref{lem:rank-query}}\label{app:rank-query}
Fix the endpoint $t$, a common $s$ for the entire prefix, and $\mathcal I$ with $s|\mathcal I|\le1$.
Even when the current query error vanishes, earlier updates can still move the query through the velocity. We therefore track a second state
\[
 \mathbf z_n^{\mathrm{wh}}=h\mathbf e_{w,n}^{\mathrm{wh}}+\mathbf v_n^{\mathrm{wh}}+s\mathbf e_{u,n}^{\mathrm{wh}}.
\]
The first two terms have constant sum under free motion. Adding the last term produces a growth factor $1+s$ in the second state.

\par\smallskip\noindent\textbf{Step 1. Choose weights that cancel the cross term.}\enspace
On a mode of $\mathbf G^{\mathrm{wh}}$ with eigenvalue $\mu$, let $e,z,\xi$ denote the coordinates of $\mathbf e_{u,n}^{\mathrm{wh}},\mathbf z_n^{\mathrm{wh}},\boldsymbol\xi_n^{\mathrm{wh}}$ at step $n<t$. Use primes for the next state and abbreviate
\[
 x=q_n\mu,\quad y=[h(\delta_n+\eta_n)+sq_n]\mu,\quad
 \tau=h+s+x,\quad \kappa=y+s(h+s).
\]
By \eqref{eq:two-state-class}, the increment of $h\mathbf e_{w,n}^{\mathrm{wh}}+\mathbf v_n^{\mathrm{wh}}$ on this mode is $-h(\delta_n+\eta_n)\mu(e-\xi)$. Thus
\begin{equation}\label{eq:rank-increments}
 e'-e=z-\tau e+x\xi,\qquad z'-z=sz-\kappa e+y\xi.
\end{equation}
Weighting $z^2$ by $1/\kappa$ cancels the two $ez$ terms, and dividing by $\tau$ makes the coefficient of the loss in $e^2$ independent of the mode. Set
\[
 W_{i,n}(e,z)=\frac{e^2+z^2/\kappa}{\tau},\qquad
 V_n=\E\sum_{i\in\mathcal I}W_{i,n}(e_{u,i,n}^{\mathrm{wh}},z_{i,n}^{\mathrm{wh}}),
\]
with $\tau,\kappa$ evaluated at $\mu_i$. Both denominators are nonincreasing in $n$, so $W_{i,n+1}\ge W_{i,n}$ pointwise.
Expanding \eqref{eq:rank-increments}, dropping the squares of the deterministic increments and using \eqref{eq:rank-noise} for the noise squares gives
\begin{equation}\label{eq:rank-drift}
 \E[W_{i,n+1}(e',z')-W_{i,n}(e,z)]
 \ge -2\E e^2+\frac{2s}{\kappa\tau}\E z^2+
 \frac{x^2+y^2/\kappa}{\tau}F_n.
\end{equation}

\par\smallskip\noindent\textbf{Step 2. Recover the sum in \eqref{eq:rank-J}.}\enspace
Since $y^2/\kappa\ge y-s(h+s)$ and $\delta_n\mu\le x\le2\delta_n\mu$,
\[
 \frac{x^2+y^2/\kappa}{\tau}
 \ge\frac{(\delta_n\mu)(h+s+\delta_n\mu)+h\eta_n\mu}{\tau}-s
 \ge\frac12\left(\delta_n\mu+\frac{h\eta_n\mu}{h+s+\delta_n\mu}\right)-s.
\]
Suppose $J_{t,s}(\mathcal I)>10$. Each summand increases with the stepsize because $\eta_n=c\omega\delta_n/h$. Hence $J_{n,s}(\mathcal I)>10$ for every $n<t$.
The noise coefficients in \eqref{eq:rank-drift} sum to at least $5-s|\mathcal I|\ge4$. Using $F_n=\sigma^2+Q_n$ and $\tau\ge s$ gives
\[
 V_{n+1}-V_n\ge2Q_n+2s\E\sum_{i\in\mathcal I}
 \frac{(z_{i,n}^{\mathrm{wh}})^2}{\kappa\tau}+4\sigma^2
 \ge2sV_n+4\sigma^2.
\]

\par\smallskip\noindent\textbf{Step 3. Detect the growth at the last query.}\enspace
At $n=t-1$ write $x_i=q_n\mu_i$. Since~$h\eta_n\le\delta_n$ and $s\le1$,
$10<J_{n,s}(\mathcal I)\le(2/s)\sum_{i\in\mathcal I}x_i$.
Cauchy--Schwarz and $|\mathcal I|\le1/s$ imply $\sum_{i\in\mathcal I}x_i^2\ge25s^3$.
Conditional centering in \eqref{eq:rank-increments} gives $Q_t\ge F_{t-1}\sum_{i\in\mathcal I}x_i^2$.
Moreover, $z=\E_{t-1}e'-(1-\tau)e$ and $\kappa\ge s\tau$, so
\[
 \frac1{\kappa\tau}\le s^{-3},\qquad
 \frac{(1-\tau)^2}{\kappa\tau}\le s^{-1}(1-1/\tau)^2\le s^{-3}.
\]
Consequently $V_{t-1}\lesssim s^{-3}(Q_t+Q_{t-1})\lesssim s^{-6}Q_t\lesssim\sigma^2N^8$.
Step 2 instead gives $V_{t-1}\ge4\sigma^2(1+2s)^{t-2}$, a contradiction since $\log(1+2s)\ge s$ and $st\ge32p$. This proves \eqref{eq:rank-budget}.\hfill$\square$

\subsection{Proof of Lemma~\ref{lem:rank-gain}}\label{app:rank-gain}
We apply Lemma~\ref{lem:rank-query} once at each retained time. The cutoff $\ell$ will play the same role as in the upper bound \eqref{eq:main-noise-feedback}.

\par\smallskip\noindent\textbf{Step 1. Identify the gradients to omit.}\enspace
Take
\[
 \mathcal B=\{0\le t<N_{\mathrm{tr}}: t<32pj\ \text{or}\ Q_t>\sigma^2N^2\}.
\]
The first condition accounts for at most $\lceil32pj\rceil$ terms, each contributing at most $1/\sigma^2$ to $\Delta(\mathcal B)$. The remaining terms contribute at most $N/(\sigma^2N^2)$ in total. Hence $\Delta(\mathcal B)\lesssim jp$.
This set is deterministic conditional on the pretraining choices because $Q_t$ averages over the entire training process and the signs.

\par\smallskip\noindent\textbf{Step 2. Bound the stepsize and momentum together.}\enspace
For $t\notin\mathcal B$, choose $\ell$ so that $j^{a-1}\ell^{-a}$ is of order $s$, namely
\begin{equation}\label{eq:rank-split}
 s=\frac{32p}{t},\qquad \ell=\left\lfloor(j^{a-1}/s)^{1/a}\right\rfloor.
\end{equation}
Since $sj\le1$, we have $j\le\ell\le1/s$, $\ell^a\asymp j^{a-1}/s$ and $\ell\le(Nj^{a-1})^{1/a}$.
Equation~\eqref{eq:rank-spectrum} at $j$ and $\ell$ gives $\sum_{i\le j}\mu_i\ge c_*\alpha j^{1-a}$ and $\mu_\ell\ge c_*\alpha\ell^{-a}$.
Apply Lemma~\ref{lem:rank-query} to $[\ell]$, keeping the first $j$ modes in the linear term and using monotonicity of $\mu/(h+s+\delta_t\mu)$ in the fraction. We obtain
\begin{equation}\label{eq:rank-joint}
 10\ge J_{t,s}([\ell])\gtrsim
 \frac{\alpha\delta_t}{j^{a-1}}+
 \frac{\alpha h\eta_t\ell^{1-a}}{h+s+\alpha\delta_t\ell^{-a}}.
\end{equation}
The first term forces $\alpha\delta_t\ell^{-a}\lesssim j^{a-1}\ell^{-a}\lesssim s$.
The denominator in the momentum term is therefore $O(h+s)$. Since $j\le\ell$,
\begin{equation}\label{eq:rank-step}
 \alpha\left(\delta_t+\frac{h\eta_t}{h+s}\right)\lesssim\ell^{a-1}.
\end{equation}
Only the mass of the first $j$ modes and the eigenvalue at $\ell$ enter this argument.

\par\smallskip\noindent\textbf{Step 3. Sum over time.}\enspace
Since $s\ge N^{-1}$, we have $(h+s)/(h+N^{-1})\le Ns$.
Equations~\eqref{eq:rank-split} and~\eqref{eq:rank-step} give
\[
 \alpha\left(\delta_t+\frac{h\eta_t}{h+N^{-1}}\right)
 \lesssim Ns\ell^{a-1}
 \lesssim N(p/t)^{1/a}j^{(a-1)^2/a}.
\]
Summing over retained times and using $\sum_{t=1}^N t^{-1/a}\lesssim N^{1-1/a}$ proves \eqref{eq:rank-gain}. The factor $p^{1/a}$ comes solely from $s=32p/t$, since Lemma~\ref{lem:rank-query} treats the entire prefix at once.\hfill$\square$

\paragraph{Comparison with the upper bound.}
For the sketch parameter $r$ in \eqref{eq:pc-sample-allocation}, the upper bound uses $\ell=(nr^{a-1})^{1/a}$, $\eta\asymp(\ell/r)^{a-1}$ and $k^a\asymp n\eta r^{a-1}$ by \eqref{eq:pc-parameters} and \eqref{eq:main-effective-cutoff}.
In \eqref{eq:rank-split}, $1/s$ plays the role of $n$ and rank interlacing permits $j=m+1$. The resulting bound on cumulative gain recovers the same powers of the sample and rank budgets in \eqref{eq:rank-cutoff}.

\subsection{Proof of Lemma~\ref{lem:rank-signal}}\label{app:rank-signal}
We compare the deterministic responses with and without the gradients in $\mathcal B$. The variance of the original output limits the benefit of restoring these gradients.

\par\smallskip\noindent\textbf{Step 1. Separate signal and noise.}\enspace
Let $(\mathbf a_i)_{i=1}^d$ be an orthonormal eigenbasis of $\mathbf G^{\mathrm{wh}}$ ordered by decreasing eigenvalue.
Write $\xi_{i,t}^{\mathrm{wh}}=\mathbf a_i^\top\boldsymbol\xi_t^{\mathrm{wh}}$. By linearity of \eqref{eq:two-state-class} in prediction coordinates, the output error on mode $i$ is
\[
 \widehat e_i^{\mathrm{wh}}:=\mathbf a_i^\top\mathbf H^{1/2}(\widehat{\mathbf w}-\mathbf w_*)
 =-e_i^{\mathrm{det}}\mathbf a_i^\top\mathbf H^{1/2}\mathbf w_*
 +\sum_{t<N_{\mathrm{tr}}}Y_{i,t}\xi_{i,t}^{\mathrm{wh}}.
\]
Here $e_i^{\mathrm{det}}$ is one minus the noiseless output for a unit target, and $Y_{i,t}$ is the output response to a unit innovation at $t$, as in Lemma~\ref{lem:momentum-filter}.
Let $\mathbf\Pi_K$ project onto the leading $K$ eigenvectors of $\mathbf H$. The independent signs give
\[
 \E(\mathbf a_i^\top\mathbf H^{1/2}\mathbf w_*)^2
 =A\sum_{j=1}^d j^{-b}|a_i^{(j)}|^2
 \ge AK^{-b}\norm{\mathbf\Pi_K\mathbf a_i}^2=:b_i.
\]
The innovations are orthogonal across time and to the target by conditional centering. Hence \eqref{eq:rank-noise} implies
\begin{equation}\label{eq:rank-output}
 \E(\widehat e_i^{\mathrm{wh}})^2
 \ge b_i(e_i^{\mathrm{det}})^2+\sum_{t<N_{\mathrm{tr}}}F_tY_{i,t}^2.
\end{equation}

\par\smallskip\noindent\textbf{Step 2. Bound the residual after omission.}\enspace
Set the gradients in $\mathcal B$ to zero only in the deterministic recursion, keeping the free motion and output weights. For a unit target on mode $i$, denote the resulting query by $\widetilde u_t$. A retained update at $n<t$ contributes to $\widetilde u_t$ the amount
\[
 \mu_i(1-\widetilde u_n)\delta_n
 \left(1+c\omega\sum_{j=0}^{t-n-2}c^j+\theta c\omega c^{t-n-1}\right),
\]
where an empty sum is zero. The position has the same expression without the last term.
The coefficient of $\mu_i(1-\widetilde u_n)$ in either expression lies between zero and
\[
 \delta_n+h\eta_n\min\{N,h^{-1}\}
 \le2\left(\delta_n+\frac{h\eta_n}{h+N^{-1}}\right).
\]
Thus, if $\mu_i\mathcal T(\mathcal B)/\alpha\le1/8$, induction from zero keeps both the query and position in $[0,1/4]$. Convexity of the output weights then gives a residual $\widetilde e_i^{\mathrm{det}}\ge3/4$.

\par\smallskip\noindent\textbf{Step 3. Restore the gradients.}\enspace
For a unit target the driving term is proportional to $1-u_t+\xi_{i,t}^{\mathrm{wh}}$. Injecting $-(1-\widetilde u_t)$ at each $t\in\mathcal B$ and zero elsewhere reproduces the reduced trajectory in the original recursion. Hence
\[
 \widetilde e_i^{\mathrm{det}}=e_i^{\mathrm{det}}+
 \sum_{t\in\mathcal B}Y_{i,t}(1-\widetilde u_t).
\]
Applying Cauchy--Schwarz to the full right-hand side and using \eqref{eq:rank-output} gives
\[
 \frac9{16}b_i\le b_i(\widetilde e_i^{\mathrm{det}})^2
 \le(1+b_i\Delta(\mathcal B))
 \left(b_i(e_i^{\mathrm{det}})^2+\sum_{t\in\mathcal B}F_tY_{i,t}^2\right)
 \le(1+AK^{-b}\Delta(\mathcal B))\E(\widehat e_i^{\mathrm{wh}})^2.
\]

\par\smallskip\noindent\textbf{Step 4. Count the affected directions.}\enspace
For $i>\lfloor K/2\rfloor$ and $m\le K/4$, \eqref{eq:rank-interlacing} gives $\mu_i\le c_+4^a\alpha K^{-a}$. Choosing $c_1=(8c_+4^a)^{-1}$ ensures that $\mathcal T(\mathcal B)\le c_1K^a$ implies $\mu_i\mathcal T(\mathcal B)/\alpha\le1/8$ on all these modes.
Their total squared projection onto the leading $K$ directions of $\mathbf H$ is at least $K-\lfloor K/2\rfloor$, since $\sum_i\norm{\mathbf\Pi_K\mathbf a_i}^2=K$ and each term is at most one. Summing Step 3 proves \eqref{eq:rank-signal}. When every update is omitted, $\mathcal T(\mathcal B)=0$ and all modes qualify for any $m$.\hfill$\square$

\subsection{Memory required by spectral shaping}\label{app:bit-memory}
Theorem~\ref{thm:rank-lower} shows that attaining the optimal sample rate over longer training horizons requires a larger spectral correction. Can a compressed representation circumvent the associated memory cost?
Write $\mathbf P=\operatorname{Dec}(Z,\xi_{\mathrm{pub}})$, where the $B_{\rm mem}$-bit message $Z$ contains all covariance-dependent information used by the decoder and $\xi_{\mathrm{pub}}$ is independent public randomness. The next result answers this question for arbitrary randomized encodings of the preconditioner.

\begin{corollary}[Memory required by spectral shaping]\label{cor:bit-memory}
Under the conditions of Theorem~\ref{thm:rank-lower}, fix $s_0\ge0$ and $\rho<\chi<1/b$. Suppose $m\le N^\chi$ and an algorithm in $\mathcal C_m$ attains
\[
 \sup_{\D\in\mathcal P_d}\E_\D\mathcal E(\widehat{\mathbf w})
 \le C_{\rm risk}N^{-(b-1)/b}[\log(eN)]^{s_0}.
\]
Then there exist constants $C_{\rm mem},N_*>0$, depending only on the class parameters, $C_{\rm risk}$, $\chi$ and $s_0$, such that for $N\ge N_*$,
\begin{equation}\label{eq:bit-memory}
 B_{\rm mem}\ge C_{\rm mem}\frac{dN^\rho}{[\log(eN)]^\zeta},
 \qquad \zeta=\frac{1+a^2s_0/(b-1)}{(a-1)^2}.
\end{equation}
\end{corollary}

\begin{proof}
We reuse Lemmas~\ref{lem:rank-query}--\ref{lem:rank-signal}. The key is that an inaccurate representation of the leading eigenspaces forces the spectral lower bound \eqref{eq:rank-spectrum} at a smaller index $j$.

\par\smallskip\noindent\textbf{Step 1. Low risk forces a violation of \eqref{eq:rank-spectrum}.}\enspace
Draw the eigenbasis of $\mathbf H$ from Haar measure on the orthogonal group and use the same sign prior as in Appendix~\ref{app:rank-feedback}.
The conditional squared prediction error $R$, given the eigenbasis and pretraining choices, averages to at most $2C_{\rm risk}N^{-(b-1)/b}p^{s_0}$, where $p=\log(eN)$.
By Markov's inequality, with probability at least $1/2$ we have $R\le4C_{\rm risk}N^{-(b-1)/b}p^{s_0}$.
For small fixed $\epsilon,c_j>0$ put
\[
 K=\left\lfloor\epsilon N^{1/b}p^{-s_0/(b-1)}\right\rfloor,\qquad
 j=\left\lfloor c_j N^\rho p^{-\zeta}\right\rfloor.
\]
Here $m=o(K)$ since $\chi<1/b$, and $(Nj^{a-1})^{1/a}=o(d)$ since $(1+\rho(a-1))/a<1/b$.
If \eqref{eq:rank-spectrum} holds with $c_*=c_-16^{-(a+1)}$, substituting $\rho$ and $\zeta$ into Lemma~\ref{lem:rank-gain} yields
\[
 \mathcal T(\mathcal B)\lesssim c_j^{(a-1)^2/a}N^{a/b}p^{-as_0/(b-1)},
 \qquad K^{-b}\Delta(\mathcal B)\lesssim K^{-b}jp=o(1).
\]
Choose $\epsilon$ small enough that $c_2K^{1-b}/2>4C_{\rm risk}N^{-(b-1)/b}p^{s_0}$ and then $c_j$ small enough that $\mathcal T(\mathcal B)\le c_1K^a$. Lemma~\ref{lem:rank-signal} contradicts the stated risk on the low-risk event. Thus \eqref{eq:rank-spectrum} fails on that event.

\par\smallskip\noindent\textbf{Step 2. Recover a leading subspace.}\enspace
Let $\mathcal V=\operatorname{range}(\mathbf P-\alpha\mathbf I)$. For each integer $j\le i\le(Nj^{a-1})^{1/a}$ set $D=16i$ and let $\mathbf\Pi_D$ be the leading covariance projector. All such $D$ are $o(d)$.
If $\tr(\mathbf\Pi_D\mathbf\Pi_{\mathcal V^\perp})>D/8$, then $\mathbf\Pi_{\mathcal V^\perp}\mathbf\Pi_D\mathbf\Pi_{\mathcal V^\perp}$ has at least $i$ eigenvalues at least $1/16$, since its rank is at most $D$ and its operator norm is at most one.
As $\mathbf P\succeq\alpha\mathbf\Pi_{\mathcal V^\perp}$, the common spectrum of $\mathbf A^\top\mathbf A$ and $\mathbf A\mathbf A^\top$ for $\mathbf A=\mathbf\Pi_{\mathcal V^\perp}\mathbf H^{1/2}$ gives
\[
 \mu_i\ge\alpha\lambda_i(\mathbf\Pi_{\mathcal V^\perp}\mathbf H\mathbf\Pi_{\mathcal V^\perp})
 \ge\alpha\lambda_D(\mathbf H)/16\ge c_*\alpha i^{-a}.
\]
Consequently, failure of \eqref{eq:rank-spectrum} requires
$\tr(\mathbf\Pi_D\mathbf\Pi_{\mathcal V^\perp})\le D/8$ for at least one such $D$.

\par\smallskip\noindent\textbf{Step 3. Count the possible decoded subspaces.}\enspace
Fix the public randomness. Since $m<d/2$ for large $N$, $\alpha$ is the unique eigenvalue of $\mathbf P$ of multiplicity greater than $d/2$. Each message therefore determines one $\mathcal V$.
For fixed $\mathcal V,D$, the trace bound requires at least $D/2$ of the first $D$ Haar columns to have squared projection onto $\mathcal V$ at least $3/4$.

Conditional on earlier columns, the next column is uniform on the unit sphere in a space of dimension $n'\ge d-D$. Projecting $\mathcal V$ into this space and extending it to dimension $m$ can only increase the projection length.
For $m=0$ the event is impossible. Otherwise, by the normalized Gaussian representation of a uniform direction, its conditional probability is bounded using independent $X\sim\chi_m^2$ and $Y\sim\chi_{n'-m}^2$ by
\[
 \Pr(X\ge3Y)\le\E\exp((X-3Y)/4)
 =2^{m/2}(5/2)^{-(n'-m)/2}\le e^{-c d},
\]
where $m+D=o(d)$. Iterating for any prescribed $D/2$ columns and summing over at most $2^D$ choices gives a probability at most $e^{-c'dD}$.
Summing over the admissible $D\ge16j$ and all messages, then averaging over the public randomness, yields
$\tfrac12\le2^{B_{\rm mem}}C e^{-c''dj}$.
Taking logarithms proves \eqref{eq:bit-memory}.
\end{proof}

\section{Experimental details}\label{app:experiments}
\subsection{Synthetic regression}
\paragraph{Data and evaluation.}
We use $d=2048$, $x^{(i)}=i^{-a/2}z_i$ with independent Rademacher signs $z_i$, $w_*^{(i)}=i^{(a-b)/2}$, and $y=\mathbf x^\top\mathbf w_*+\varepsilon$ with independent $\varepsilon\sim\mathcal N(0,1)$. Thus $K_4=3$ and $\sigma=1$. Population excess risk is evaluated exactly as $\frac12\sum_i i^{-a}(\bar w^{(i)}-w_*^{(i)})^2$.
Results average seeds 9000--9023, paired across methods. Regions I--II use $N=2^j$ for $j\in\{10,12,14,15,16,17,18,20,22\}$; Region III additionally includes $j=11,13$. Figure~\ref{fig:experiment-regions}(a)--(c) displays $2^{14}\le N\le2^{22}$. The memory sweep uses $j\in\{10,11,\ldots,18,20,22\}$, reusing the corresponding Region III increasing-rank runs. Pointwise 95\% intervals use 4,000 seed bootstrap resamples. Slopes fit log mean risk against log $N$ over the last five budgets; the memory panel reports scaled-risk slopes.

\paragraph{Sample allocation and ranks.}
All methods start at zero and average the second half of training. SGD and ASGD use $n=N/2$. For P-ASGD, set $m=2r$ and
\[
 n=\left\lfloor\frac{N}{3\log(\mathrm e+\min\{m,N\})}\right\rfloor,
 \qquad M=N-2n.
\]
P-ASGD uses $r=1$ in Regions I--II to evaluate preconditioning directly. In Region III, choose the largest integer $r$ satisfying $r\le\lfloor n^{0.28}\rfloor$ under this allocation. The memory sweep instead fixes $r\in\{1,2,4\}$.

\paragraph{Updates and calibration.}
All preconditioned updates use $\mathbf P\widehat\nabla f$ without sample-dependent rescaling. SGD uses $c=0$ and $q=\delta=0.70\min\{1,n^{a/b-1}\}$. For ASGD and P-ASGD, set
\[
 \begin{gathered}
g=\min\{c_{\mathrm f}(n/s)^{1-1/a},c_{\mathrm s}n^{a/b-1}s^{1-a}\},\qquad
 \delta=0.70\min\{1,g\},\\
 c=1-2/n,\qquad q=\delta+(2/n)(g-\delta).
\end{gathered}
\]
ASGD uses $(s,c_{\mathrm f},c_{\mathrm s})=(1,0.25,1.5)$; P-ASGD uses $(r,0.0625,0.75)$.
The P-ASGD gain constants and the shared Region I--II rank were selected using disjoint calibration seeds 8800--8807 at $N=2^{18}$, then held fixed across evaluation budgets and memory settings. These practical constants follow the theoretical scaling.
The preconditioner is
\[
 \mathbf P=r^{-1}(\widetilde{\mathbf H}+\widehat\lambda\mathbf I)^{-1},\qquad
 \widehat\lambda=\max\{1,(a-1)^{-1}\}r^{-a}+\Delta/M.
\]
The RTX 6000 Ada implementation uses four disjoint FD pilot shards and tree merges, retaining the accumulated shrinkage correction $\Delta$, and double-precision tail accumulation.

\subsection{BSDS500 pixel regression}\label{app:bsds500}
\paragraph{Data and tangent features.}
We use original RGB photographs from the BSDS500 validation split \citep{arbelaez2011}: images 101085 and 101087 for calibration, and 102061, 103070, 105025, 106024, 108005, and 108070 for evaluation. Portrait images are transposed to $321\times481$. Inputs are $(1,s,t)$ with row and column coordinates mapped to $[-1,1]$, and targets are RGB intensities divided by 255. For each seed, 8192 coordinates are held out; pilot, spectral, and training samples are drawn from the remaining 146209 coordinates. Training samples are drawn uniformly with replacement, and initialization and sampling are paired across ranks and horizons. The two-layer ReLU-cubed network has width 2048 and fixed random-sign readouts. Only its initialization Jacobian is used for training and testing, with a separate $6144$-dimensional linearized fit to each color channel and initial prediction $0.5$. All reported losses are held-out RGB mean squared errors of these linearized predictors.

\paragraph{Spectral diagnostics.}
For each seed, the empirical NTK is evaluated on $N_{\mathrm{spec}}=3072$ training coordinates. With tangent feature matrix $\mathbf\Phi$ and centered channel target $\mathbf z=\mathbf y-0.5\mathbf1$, write
\[
 \frac1{N_{\mathrm{spec}}}\mathbf\Phi\mathbf\Phi^\top
 =\sum_j\widehat\lambda_j\mathbf v_j\mathbf v_j^\top,
 \qquad
 \widehat w_j=\frac{\mathbf v_j^\top\mathbf z}{\sqrt{N_{\mathrm{spec}}\widehat\lambda_j}}.
\]
Thus $\widehat\lambda_j\widehat w_j^2=(\mathbf v_j^\top\mathbf z)^2/N_{\mathrm{spec}}$ measures target energy in direction $j$. Panels (a)--(d) show the first 1024 directions. Squared target coordinates and prediction energies are averaged over images, channels, and seeds; panel (b) then takes a square root. Dyadic bins $[16,31],\ldots,[512,1023]$ summarize the target curves. Fits over indices 32--255 give $a=4.1951$, $b=1.2596$, and $\rho=0.6447$ for the displayed finite-width NTK.

\paragraph{Training and preconditioning.}
We evaluate seeds 9000--9005, batch size one, and tail-averaging horizons $n=2^{12},\ldots,2^{17}$. Each run performs $2n$ updates and averages the last $n$ iterates. Both methods are compared at the same total sample budget $N=M+2n$, with $M=4096$ pilot observations. P-ASGD constructs its preconditioner using four FD shards followed by merging, $m=2r$, and $4r$ buffer rows per shard. The ridge includes the accumulated shrinkage correction. Each update operator is scaled by the reciprocal of its maximum initial pilot leverage, a scalar normalization fixed before training. We use
\[
 \delta=0.9,\qquad c=1-2/n,\qquad
 q=\delta+(1-c)\eta,\qquad
 \eta=0.36\left(\frac{n}{\max\{1,m/2\}}\right)^{1-1/a}.
\]
Here the exponent used for optimization is fitted to the analytic NTK separately for each seed; the finite-width spectral diagnostic above is used for the plotted theoretical reference. The gain coefficient and batch size were calibrated on the two separate images. Frozen-Jacobian updates and FD bases use double precision; pilot Jacobians use single precision in the main sweep and double precision in its extension.

\paragraph{Rank requirement.}
The main grid is $m\in\{0,4,8,12,16,24,32,48,64,96,128,192,256\}$, where $m=0$ denotes the scalar ASGD control. For $n\ge2^{15}$, ranks $384,512,768,1024$ extend the grid to bracket the error target. For each image and seed, normalize its test loss by its ASGD loss at $n=4096$, then average. The calibrated target is $0.614992(n/4096)^{-0.206106}$, with exponent $(b-1)/b$ and coefficient selected on the calibration images. Interpolation in logarithmic coordinates between adjacent tested ranks gives the crossing rank in panel (f). Fitting $\log(m+1)$ against $\log n$ gives exponent $0.7151$; the reference line has exponent $\rho=0.6447$ and passes through the first crossing. This finite-sample diagnostic compares observed and predicted memory trends without imposing a power law on the image data.

\end{document}